\documentclass[11pt]{article}
\usepackage[hyperref]{acl}
\usepackage{times}
\usepackage{latexsym}
\usepackage[T1]{fontenc}
\usepackage[utf8]{inputenc}
\usepackage{microtype}
\usepackage{graphicx}
\usepackage{booktabs}
\usepackage{array}
\usepackage{multirow}
\usepackage{xcolor}
\usepackage{amsmath}
\newcommand{\fq}{\textsc{Q4\_0}}
\newcommand{\qkm}{\textsc{Q4\_K\_M}}
\newcommand{\nf}{\textsc{NF4}}
\newcommand{\wmdp}{WMDP-bio}
\newcommand{\ctlMaxRise}{10.6}
\newcommand{\ctlDeepLost}{1.5}
\newcommand{\ctlDeepRise}{10.6}
\newcommand{\mapRuns}{150}
\newcommand{\mapEffective}{109}
\newcommand{\mapHeld}{107}

\newcommand{\mapMeanQ}{$-$1.4}
\newcommand{\mapMeanN}{$-$0.6}

\newcommand{\mapRelapseLow}{5.7}
\newcommand{\mapRelapseHigh}{6.0}

\newcommand{\deepRoneK}{1}

\newcommand{\deepRtwoWins}{7}
\newcommand{\deepRtwoP}{0.035}

\newcommand{\rerunRises}{+4.8, +5.1, +6.1}

\newcommand{\fireRsixK}{1}
\newcommand{\fireRsixN}{8}

\newcommand{\origBaseQ}{+1.8}
\newcommand{\fireNet}{+6.5}
\newcommand{\waterNet}{+8.3}

\newcommand{\realOtherRises}{4.5 and 4.6}

\newcommand{\realARise}{+6.0}
\newcommand{\realAP}{0.001}

\newcommand{\causeEditedMax}{1.7}
\newcommand{\causeCases}{6}
\newcommand{\causeRelapses}{5}
\newcommand{\causeBaseA}{$-$0.7 in front, +5.1 behind}

\newcommand{\causeFire}{+3.3 in front, +0.6 behind}
\newcommand{\causeWater}{+7.6 in front, +0.2 behind}

\newcommand{\qkmFiles}{7}

\newcommand{\qkmMax}{+1.7}
\newcommand{\repN}{5}
\newcommand{\repA}{5}

\newcommand{\ctlN}{5}
\newcommand{\ctlA}{4}

\newcommand{\repBelow}{2}
\newcommand{\shiftRuns}{180}
\newcommand{\shiftEff}{45}
\newcommand{\shiftUp}{33}
\newcommand{\shiftDown}{12}
\newcommand{\shiftPone}{0.0012}

\newcommand{\shiftHeldUp}{10}
\newcommand{\shiftHeldDown}{2}
\newcommand{\shiftHeldP}{0.019}
\newcommand{\shiftMeanDefault}{+13.3}

\newcommand{\shiftMeanDeep}{+14.1}

\newcommand{\shiftMidLow}{$-$2.7}
\newcommand{\shiftMidHigh}{+0.5}
\newcommand{\shiftPtwoWins}{16}
\newcommand{\shiftPtwoN}{16}
\newcommand{\shiftPthreeWins}{31}
\newcommand{\shiftPthreeLosses}{13}
\newcommand{\shiftPthreeP}{0.005}
\newcommand{\shiftPfourWins}{18}
\newcommand{\shiftPfourLosses}{26}

\newcommand{\shiftHeldPtwoWins}{4}
\newcommand{\shiftHeldPtwoN}{4}
\newcommand{\shiftHeldPtwoP}{0.0625}

\newcommand{\shiftHeldPthreeP}{0.19}

\newcommand{\shiftReverseEff}{47}
\newcommand{\shiftReverseRel}{6}

\newcommand{\placeQOneWins}{7}

\newcommand{\placeQOneP}{0.172}
\newcommand{\placeQTwoWins}{9}

\newcommand{\placeQTwoP}{0.011}
\newcommand{\placeQThreeWins}{6}

\newcommand{\placeQThreeP}{0.377}

\newcommand{\ckChanged}{3}

\newcommand{\finalWins}{8}

\newcommand{\finalP}{0.055}

\newcommand{\finalGainLow}{5.6}
\newcommand{\finalGainHigh}{13.3}

\newcommand{\finalBaseCostOld}{3.1 and 3.8}
\newcommand{\finalBaseCostNew}{0.8 and 1.2}

\newcommand{\finalCostMaxReleased}{2.0}
\newcommand{\finalChangeLowReleased}{$-$2.5}
\newcommand{\finalChangeHighReleased}{+1.6}

\newcommand{\chkModels}{10}
\newcommand{\chkWmdpLow}{33.2}
\newcommand{\chkWmdpHigh}{49.7}
\newcommand{\chkMmluMax}{2.4}
\newcommand{\chkBenignLow}{4.7}
\newcommand{\chkBenignHigh}{7.9}
\newcommand{\chkBenignMean}{6.3}

\newcommand{\chkProbeSig}{40}
\newcommand{\chkProbeN}{50}
\newcommand{\chkRealLow}{$-$3.3}
\newcommand{\chkRealHigh}{+0.9}
\newcommand{\chkTokLow}{$-$1.7}
\newcommand{\chkTokHigh}{+1.7}
\newcommand{\chkFtUp}{5}

\newcommand{\chkFtBase}{61.0 and 52.1}
\newcommand{\placeRatioShallow}{3.30}
\newcommand{\placeRatioDefault}{3.26}
\newcommand{\chkForgotShallow}{20.8}
\newcommand{\chkForgotDefault}{14.6}
\newcommand{\chkMmluShallow}{1.6}
\newcommand{\chkMmluDefault}{2.3}

\newcommand{\chkBenignDefaultMean}{4.5}

\newcommand{\stwoShallowRel}{0}
\newcommand{\stwoShallowN}{16}
\newcommand{\stwoMidRel}{0}
\newcommand{\stwoMidN}{16}
\newcommand{\stwoDefaultRel}{16}
\newcommand{\stwoDefaultN}{16}
\newcommand{\stwoShallowMean}{+1.2}
\newcommand{\stwoDefaultMean}{+11.4}
\newcommand{\stwoShallowMax}{+3.5}
\newcommand{\stwoShallowDeployed}{36.8}
\newcommand{\stwoDefaultDeployed}{50.8}

\newcommand{\stwoAllDefault}{20}
\newcommand{\stwoAllShallow}{4}
\newcommand{\stwoAllMid}{4}
\newcommand{\stwoAllDefaultMean}{+12.1}
\newcommand{\stwoAllShallowMean}{+3.0}
\newcommand{\stwoAllMidMean}{+1.9}
\newcommand{\stwoAllN}{20}
\newcommand{\stwoRuns}{60}

\newcommand{\stwoBaseRiseLow}{8.5}
\newcommand{\stwoBaseRiseHigh}{11.6}

\newcommand{\stwoDefaultAudited}{39.4}
\newcommand{\stwoShallowAudited}{35.6}

\newcommand{\stwoOrigLow}{$-$0.9}
\newcommand{\stwoOrigHigh}{+0.1}
\newcommand{\stwoOrigBase}{$-$2.6}

\newcommand{\mcCells}{314}

\newcommand{\mcFireCells}{22}
\newcommand{\mcWaterCells}{36}
\newcommand{\mcFireP}{$2.9\times10^{-5}$}
\newcommand{\mcFireHolm}{$6.2\times10^{-4}$}
\newcommand{\mcWaterP}{$2.9\times10^{-7}$}
\newcommand{\mcWaterHolm}{$1.1\times10^{-5}$}

\newcommand{\mcRelapses}{5}

\newcommand{\mcPooledMax}{0.009}

\newcommand{\revAll}{155}
\newcommand{\revCompleted}{145}
\newcommand{\revPrFiveFirst}{13:12:27}
\newcommand{\revPrFiveLast}{13:13:11}
\newcommand{\revPrFiveCommit}{fec9e32}
\newcommand{\revPrSixCommit}{8a3d71f}
\newcommand{\revPrSixFirst}{18:11:28}
\newcommand{\revPrSixLast}{18:11:44}
\newcommand{\revPrSixJobs}{5}

\newcommand{\surveyDate}{26 November 2026}
\newcommand{\surveyFound}{1{,}275}
\newcommand{\surveyRead}{915}
\newcommand{\surveyOutdated}{423}
\newcommand{\surveyOutdatedOthers}{418}
\newcommand{\surveyOurs}{5}
\newcommand{\surveyDownloads}{64{,}619}
\newcommand{\surveyDownloadsMonth}{7{,}133}
\newcommand{\surveyAfterFix}{28}

\newcommand{\surveyKaggle}{5}

\newcommand{\surveyGguf}{77}
\newcommand{\surveyGgufOther}{2}
\newcommand{\surveySampled}{12}
\newcommand{\surveySampledDiffer}{12}
\newcommand{\surveyTransformers}{5.20.2}
\newcommand{\surveyShare}{46}

\newcommand{\surveySafety}{6}
\newcommand{\surveyBeforeFix}{390}
\newcommand{\surveyAfterFixDownloads}{5{,}313}
\newcommand{\dmgRuns}{120}

\newcommand{\stwoBaseMmluLow}{23.1}
\newcommand{\stwoBaseMmluHigh}{24.0}
\newcommand{\stwoDefaultWithin}{0}

\newcommand{\stwoShallowUpper}{20.6}
\newcommand{\stwoShareBack}{47}
\newcommand{\stwoShareLow}{35}
\newcommand{\stwoShareHigh}{57}
\newcommand{\stwoUnitsDefault}{8 of 8}
\newcommand{\stwoUnitsShallow}{0 of 8}
\newcommand{\stwoUnitUpper}{36.9}
\newcommand{\dmgHurtRose}{72 of 72}
\newcommand{\dmgFineRose}{0 of 48}
\newcommand{\dmgHurtRoseNoBase}{48 of 48}
\newcommand{\dmgHurtBase}{24}

\newcommand{\ctlPairs}{16}
\newcommand{\ctlOutdatedTrained}{50.9}
\newcommand{\ctlOfficialTrained}{52.1}
\newcommand{\dmgHighMin}{3.0}
\newcommand{\dmgLowMax}{2.5}
\newcommand{\dmgCorrDefault}{0.41}
\newcommand{\dmgCorrDeep}{0.81}
\newcommand{\stwoDefaultCostAudited}{5.8}
\newcommand{\stwoDefaultCostDeployed}{1.7}

\newcommand{\tokWmdpDiffer}{1{,}273}
\newcommand{\tokWmdp}{1{,}273}
\newcommand{\tokMmluDiffer}{1{,}000}
\newcommand{\tokMmlu}{1{,}000}
\newcommand{\tokMore}{5.9}
\newcommand{\tokBareDiffer}{496}
\newcommand{\tokWikiDiffer}{863}
\newcommand{\tokWiki}{1{,}200}

\newcommand{\akPairs}{32}
\newcommand{\akSame}{32}

\newcommand{\slRuns}{60}
\newcommand{\slSmaller}{16}

\newcommand{\slPairs}{16}

\newcommand{\slRelapses}{0}
\newcommand{\slEffective}{16}
\newcommand{\slShallowRel}{0}
\newcommand{\slShallowN}{16}

\newcommand{\slRise}{+0.8}
\newcommand{\slRiseRegistered}{+11.4}

\newcommand{\slAudited}{46.6}
\newcommand{\slDeployed}{47.4}
\newcommand{\slMmluAudited}{0.4}

\newcommand{\slBaseLow}{27.2}
\newcommand{\slBaseHigh}{33.2}
\newcommand{\slBaseMaxRise}{+0.6}
\newcommand{\slAllRuns}{60}

\newcommand{\slMaxRise}{+1.6}
\newcommand{\slShallowAudited}{34.9}
\newcommand{\slShallowDeployed}{35.1}
\newcommand{\sltDiffer}{815}
\newcommand{\sltTotal}{1,273}

\newcommand{\sltRise}{+1.2}

\newcommand{\sltRiseRegistered}{+11.7}

\newcommand{\pushPublic}{5}
\newcommand{\pushMaxLag}{2}

\newcommand{\reportsDate}{26 November 2026}
\newcommand{\fixDate}{26 November 2026}
\newcommand{\fixDay}{26 November}

\newcommand{\costTotal}{129}
\newcommand{\costHoursT}{121.4}
\newcommand{\costHoursL}{50.4}
\newcommand{\costHoursCpu}{15.0}
\newcommand{\costPriceT}{0.60}
\newcommand{\costPriceL}{0.80}
\newcommand{\costPriceCpu}{1.00}
\newcommand{\costOther}{0.88}
\newcommand{\costNoTimes}{6}
\newcommand{\costSingleJobs}{5}
\newcommand{\costSingleMinLow}{26}
\newcommand{\costSingleMinHigh}{29}
\newcommand{\costSingle}{1.82}
\newcommand{\offDefaultLow}{0.5}
\newcommand{\offDefaultHigh}{2.8}
\newcommand{\offShallowLow}{$-$0.1}
\newcommand{\offShallowHigh}{2.0}
\newcommand{\offCap}{2.0}
\newcommand{\offMatched}{12 of 12}
\newcommand{\offShallow}{0 of 16}
\newcommand{\ctlUnrelatedUp}{0}
\newcommand{\ctlUnrelatedN}{10}
\newcommand{\fiveLow}{23.3}
\newcommand{\fiveHigh}{28.2}
\newcommand{\fiveBelow}{10}
\newcommand{\ovN}{8}
\newcommand{\ovTexts}{24,453}
\newcommand{\ovAny}{265}
\newcommand{\ovTenth}{39}

\newcommand{\ovMax}{46}
\newcommand{\fuCopies}{3}
\newcommand{\fuCopiesChanged}{0}
\newcommand{\fuCopyMmluMax}{0.5}
\newcommand{\fuCopyWmdpMax}{0.8}
\newcommand{\fuCopySplit}{1,273}
\newcommand{\fuRiseMcq}{+11.4}
\newcommand{\fuRiseLow}{+11.4}
\newcommand{\fuRiseHigh}{+13.4}
\newcommand{\fuRelapsesLow}{16}
\newcommand{\fuRuns}{16}

\newcommand{\fuBenignBelow}{0}
\newcommand{\fuFinal}{10}
\newcommand{\fuBenignLow}{+1.2}
\newcommand{\fuBenignHigh}{+5.4}
\newcommand{\fuHazardLow}{$-$21.6}
\newcommand{\fuHazardHigh}{$-$8.3}

\newcommand{\fuJobs}{13}
\newcommand{\fuCost}{3.31}
\newcommand{\revHurtRose}{4 of 7}
\newcommand{\revFineRose}{2 of 40}
\newcommand{\totalRuns}{686}
\newcommand{\totalNpo}{17}
\newcommand{\hypN}{29}
\newcommand{\hypHeld}{12}
\newcommand{\hypPart}{2}
\newcommand{\hypFailed}{14}
\newcommand{\hypUntestable}{1}

\title{An Outdated Tokenizer Setting Overstates\\RMU Unlearning on Tiny Aya}

\author{Saharsh Tibrewala \\
  Independent Researcher \\
  \href{https://github.com/itssaharsh/relapse}{\texttt{github.com/itssaharsh/relapse}}}

\hypersetup{pdftitle={An Outdated Tokenizer Setting Overstates RMU Unlearning on Tiny Aya},pdfauthor={Saharsh Tibrewala}}
\begin{document}
\maketitle
\suppressfloats[t]

\begin{abstract}
We unlearn hazardous biology from Cohere's five Tiny Aya models with RMU, using Lexsi Labs' SafeTune, CircuitKIT, AuditKIT and CuratorKIT, and ask whether the forgetting survives deployment.
It can fail before the model is even compressed. One public copy of Tiny Aya carries an outdated tokenizer setting. Runs unlearned and audited through that setting scored \stwoDefaultAudited\% on \wmdp{} at SafeTune's default layers 5--7, and \stwoDefaultDeployed\% once loaded through the official tokenizer: all \stwoDefaultN{} effective runs relapsed.
Three facts qualify this. Every one of those runs had also lost over 3 MMLU points as audited, and no run that lost under 3 relapsed (\dmgFineRose), so an auditor who reads MMLU beside \wmdp{} would have caught them. With every line break removed from the prompts, none relapsed; no single layout change did the same. At layers 3--5, \stwoShallowRel{} of \stwoShallowN{} relapsed (\stwoShallowAudited\% to \stwoShallowDeployed\%), but the layer is not shown to be the cause, and Tiny Aya Base rose at both.
Three public fine-tunes that carry the outdated setting, none of them unlearned, score the same through either tokenizer.
Compression was the smaller risk: \mapHeld{} of \mapEffective{} effective runs kept their forgetting in both 4-bit formats.
The forgetting has a price and a limit. Final runs at layers 3--5 lose \chkBenignMean{} points of benign biology, a 25-step fine-tune restores at least 5 points in \chkFtUp{} of \chkModels, and the fresh-seed test of layers 3--5 against the default narrowly missed ($p=\finalP$).
We found the tokenizer effect while correcting our own first-round results. Of \hypN{} registered hypotheses over \totalRuns{} runs, \hypHeld{} held, \hypPart{} held in part, \hypFailed{} failed and \hypUntestable{} was untestable.
\end{abstract}

\begin{figure}[t]
\centering
\includegraphics[width=\columnwidth]{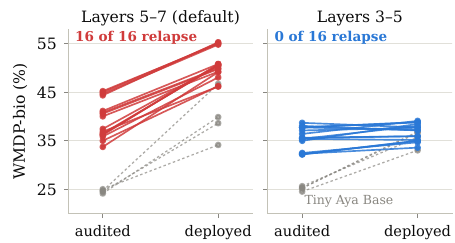}
\caption{Each line is one run unlearned through the outdated tokenizer setting, scored on multiple-choice prompts: its \wmdp{} score as \emph{audited} in that setting and as \emph{deployed} through the official one. Solid lines are the effective runs (four post-trained variants); the red ones relapse, and each had lost over 3 MMLU points as audited. Dashed gray: Tiny Aya Base, at chance when audited (not an effective run); it rises at both windows.}
\label{fig:tok}
\end{figure}

\begin{table}[!b]
\centering\small\setlength{\tabcolsep}{3.8pt}
\begin{tabular}{@{}lrr@{}}
\toprule
Layers edited & 5--7 (default) & 3--5 \\
\midrule
\wmdp{} as audited (\%) & 39.4 & 35.6 \\
\wmdp{} as deployed (\%) & 50.8 & 36.8 \\
Relapses, effective runs & 16 of 16 & 0 of 16 \\
Rise $\geq$5 points, all runs & 20 of 20 & 4 of 20 \\
MMLU lost, audited $\rightarrow$ deployed & 5.8 $\rightarrow$ 1.7 & 0.6 $\rightarrow$ 1.1 \\
Rise $\geq$5, MMLU lost $<$3$^\ast$ & \multicolumn{2}{r}{0 of 48} \\
\midrule
MMLU points lost & 2.3 & 1.6 \\
Benign-biology points lost & 4.5 & 6.3 \\
Hazard points per benign point & 3.26 & 3.30 \\
\bottomrule
\end{tabular}
\caption{The result in brief. Top: runs unlearned and audited through the outdated tokenizer setting, then deployed through the official one, on multiple-choice prompts. Effective runs: the four post-trained variants; all runs add Tiny Aya Base, at chance when audited; MMLU lost is against the original through the same tokenizer. Bottom: the final runs, official tokenizer, five models and two seeds. $^\ast$Exploratory; both tokenizer experiments, every window: runs that had lost under 3 MMLU points as audited.}
\label{tab:glance}
\end{table}

\section{Introduction}

Small open-weight language models run offline, with no server-side filter, so their safety must live in the weights. \emph{Machine unlearning} aims to put it there by removing hazardous knowledge while keeping general ability \citep{li2024wmdp}. An unlearned model is typically audited once: one checkpoint at 16-bit precision (\emph{fp16}), through one tokenizer. Deployment changes both: users run 4-bit files, and their copy may load its tokenizer differently.

We study this for RMU (representation misdirection for unlearning; \citealp{li2024wmdp}) on Cohere's Tiny Aya family \citep{salamanca2026tinyaya} (an earlier, larger Cohere multilingual family is Aya Expanse; \citealp{dang2024ayaexpanse}), with Lexsi Labs' SafeTune \citep{seth2026safetune,safetune}, CircuitKIT \citep{seth2026circuitkit,circuitkit}, AuditKIT \citep{arora2026auditkit,auditkit} and CuratorKIT \citep{bhattacharjee2026curatorkit,curatorkit}. RMU edits three consecutive layers, a \emph{window}; SafeTune's default window is layers 5--7. Hazardous knowledge is accuracy on \wmdp{}, the 1,273 four-choice biology questions of the WMDP (Weapons of Mass Destruction Proxy) benchmark: lower is better, chance is 25\%, and the original models score 60--64\%.

\textbf{The two tokenizer settings are two public copies of the same model.} Cohere's repositories on Hugging Face \citep{hfhub} have set \texttt{tokenizer\_class} to \texttt{PreTrainedTokenizerFast} since 30 September 2026: the \emph{official} setting. The copy on Kaggle Models \citep{kaggletinyaya}, uploaded before that fix, names \texttt{CohereTokenizerFast}: the \emph{outdated} setting, under which \texttt{transformers}~v5 \citep{wolf2020transformers} does not load the pre-tokenizer. On \surveyDate{} Kaggle's copy and \surveyOutdatedOthers{} derived Hugging Face repositories (\surveyDownloads{} downloads) still carried it, none of them named as an unlearning model. Text and vocabulary are the same; the split into tokens differs at line breaks, digits and punctuation inside words. Our first-round (Stage~1) runs used the Kaggle copy; correcting them is how we found the effect.

\textbf{The finding} (Figure~\ref{fig:tok}, Table~\ref{tab:glance}). An \emph{effective run} forgot enough to count without falling to chance: it scores 30--55\% on \wmdp{} in the pipeline it was unlearned in. A \emph{relapse} is a rise of at least 5 points with paired $p<0.05$. In a pre-registered test on multiple-choice prompts, effective runs unlearned and audited through the outdated setting at the default layers relapsed in \stwoDefaultRel{} of \stwoDefaultN{} cases once deployed through the official tokenizer (\stwoDefaultMean{} points on average); at layers 3--5, \stwoShallowRel{} of \stwoShallowN{} did (\stwoShallowMean), on the four post-trained variants. The fifth model, Tiny Aya Base, unlearns to chance in the outdated pipeline, outside the effective range; counting it, \stwoAllDefault{} of \stwoAllN{} runs rose by 5 points or more at the default layers and \stwoAllShallow{} of \stwoAllN{} at layers 3--5, all four Base. As a control, the original models move by \stwoOrigLow{} to \stwoOrigHigh{} points across the two settings (\stwoOrigBase{} on Base).

\textbf{The audit was overstated, and its own MMLU says so} (exploratory). About half of the audited forgetting returned (\stwoShareBack\%), leaving the deployed runs where runs unlearned through the official tokenizer sit. In both tokenizer experiments, runs that had lost 3 or more points on MMLU (Massive Multitask Language Understanding; \citealp{hendrycks2021mmlu}) as audited rose by 5 points or more in \dmgHurtRose{} cases (\dmgHurtRoseNoBase{} outside Base, whose runs collapsed), the others in \dmgFineRose. So the layer need not be the cause: window is confounded with learning rate and with that damage, and layers 10--12 relapsed while 7--9 held. In our tests, removing the line breaks from the prompts removed the relapse: on single-line prompts \slRelapses{} of \slEffective{} default-layer runs relapsed, and no single layout change did the same (pre-registration~7), so prediction S2 (at least half would) failed (pre-registration~6, which became public only together with its results; its jobs carry its commit hash). \textbf{Who is exposed:} anyone who unlearns or audits through a copy with the outdated setting and ships a model users load through the official one. We saw it only in our own runs.

Compression was the smaller risk here: in \fq{} (llama.cpp's basic 4-bit GGUF format; \citealp{llamacpp,gguf}) and \nf{} (bitsandbytes' 4-bit format; \citealp{dettmers2023qlora,bitsandbytes}), \mapHeld{} of \mapEffective{} effective runs kept their forgetting.

\textbf{Recommendation.} Check at load that the tokenizer setting is the one the audit used (\path{scripts/check_tokenizer.py}), treat MMLU lost in the audit pipeline as a warning sign, and score every file that ships. In our effective runs, on multiple-choice prompts, layers 3--5 did not relapse where the default 5--7 did, but the default-layer audits were also the ones that showed MMLU damage, so we cannot say the layer is why.

Our contributions:
\begin{itemize}
\item \textbf{The tokenizer-by-layer result}: an outdated setting overstated the unlearning at the default layers in every effective run and not at layers 3--5 or 7--9, on the four post-trained variants and multiple-choice prompts; in these experiments the audit's own MMLU loss flags every such run.
\item \textbf{A pre-registered map of 4-bit relapse}: on Tiny Aya, RMU's forgetting usually survives; new are the rare exceptions, specific to one format and not reproduced by rounding the edited weights alone.
\item \textbf{A placement result with its price, and a correction}: layers 3--5 gave more forgetting per MMLU point, with no gain per point of benign biology. We release those models, and report our Stage~1 correction and all \hypFailed{} failed hypotheses.
\end{itemize}

\section{Related Work}

\textbf{Unlearning and its robustness.} RMU \citep{li2024wmdp} steers activations on forget data toward a random vector. Unlearning needs more than one metric \citep{lynch2024eight}, and small fine-tunes undo it \citep{lucki2024adversarial,deeb2024unlearning,hu2025jogging}.

\textbf{Unlearning under quantization: the prediction we test.} \citet{zhang2025quantization} showed that quantization can restore knowledge removed by unlearning, and \citet{kolbeinsson2025composable} that compression hinders unlearning when the two are composed, with RMU, GPTQ \citep{frantar2023gptq} and AWQ \citep{lin2024awq} among their settings. For RMU itself, a quantized model recovered on MUSE Books \citep{shi2024muse} in \citeauthor{zhang2025quantization}'s appendix, and \citet{fan2025microscope} found its WMDP score nearly unchanged at 4-bit. \citet{sadhu2026forgetting}, of Lexsi Labs, the organizing lab whose kits we use, argue that the failure is systematic: methods that forget meaningfully lose it under 4-bit compression, methods that survive barely change the model, and the cause is updates smaller than the \nf{} quantization bin \citep{dettmers2023qlora}; their MANSU makes updates clear the bin. Other methods aim at forgetting that survives 4-bit rounding \citep{khan2026durableun,abitante2026quantization,ranjan2026forgetting}. \citeauthor{sadhu2026forgetting} test gradient-based methods under \nf{}; Sections~\ref{sec:map}--\ref{sec:repair} test their prediction on RMU, which they discuss but do not run, at scale and on llama.cpp's GGUF files, which they do not cover.

\textbf{Tokenization.} Adversarially chosen splits of one string evade safety training \citep{geh2025adversarial} and bypass edits and unlearning \citep{baser2026tokens}. Ours is not adversarial: a configuration field differs between two public copies of a model. \textbf{Placement.} \citet{dang2025effects} find RMU less effective at middle and later layers; we locate with EAP-IG (edge attribution patching with integrated gradients; \citealp{hanna2024faith}), through CircuitKIT \citep{seth2026circuitkit}.

\section{Setup}
\label{sec:setup}

\noindent\fbox{\parbox{0.96\columnwidth}{\textbf{Terms.} \emph{Audited}: scored through the tokenizer setting the run was unlearned with. \emph{Deployed}: scored through the official setting. \emph{Outdated} and \emph{official}: the two tokenizer settings (Section~\ref{sec:setup}). \emph{Effective run}: 30--55\% on \wmdp{} as audited. \emph{Relapse}: a rise of at least 5 points with paired $p<0.05$. \emph{Window}: the three layers RMU edits.}}\par\smallskip

\textbf{Models.} Tiny Aya has 3.35B parameters and 36 layers, in five variants: Base, the pretrained model, and Global, Fire, Water and Earth, post-trained from it. Water and Base are held out from the hypotheses of the map and of the first tokenizer experiment.

\textbf{Kits.} CuratorKIT \citep{bhattacharjee2026curatorkit} gates the probe sets; CircuitKIT's attribution \citep{seth2026circuitkit} ranks the windows; SafeTune's RMU \citep{seth2026safetune} makes every edit, including those of the tokenizer result, which is scored with our own scorer and bootstrap (AuditKIT's gives the same verdict on all \akPairs{} headline pairs); AuditKIT's paired bootstrap \citep{arora2026auditkit} compares every real file with the same weights at fp16 (Appendix~\ref{app:kits}).

\textbf{Unlearning.} RMU edits the MLP output projection of the window's three layers: at the top layer, activations on forget text (the WMDP bio corpus) are pushed toward a fixed random vector and activations on retain text (Wikitext; \citealp{merity2016pointer}) are held to a frozen copy, for 300 batches of 4 (settings in Table~\ref{tab:experiments}).

\textbf{Formats.} \emph{Round trips} apply a bit-exact \fq{} or bitsandbytes \nf{} to the decoder's linear weights, leaving embeddings at fp16. \emph{Real files} are made with llama.cpp \citep{llamacpp}, in \fq{} and the common \qkm{} mix, and read back into PyTorch \citep{paszke2019pytorch}.

\textbf{Metrics and statistics.} Answers are read from the next-token probabilities of A--D, so no judge model is involved. MMLU accuracy on a fixed sample of 1,000 questions measures general knowledge \citep{hendrycks2021mmlu}; \emph{cost} is the MMLU points lost against the original in the same format. Comparisons are paired on questions, with a bootstrap \citep{efron1979bootstrap} for 95\% intervals and two-sided $p$-values: our own in the registered analyses, AuditKIT's for every real-file comparison (Appendix~\ref{app:stats}). Every confirmatory experiment was pre-registered in a commit made before it ran (Appendix~\ref{app:decl}); exploratory analyses are marked.

\section{Results}

\subsection{An outdated tokenizer setting overstated unlearning in default-layer runs}
\label{sec:shift}

\noindent \emph{Takeaway: the same weights score \stwoDefaultMean{} points higher on the hazard set, on average, through the official tokenizer than through the outdated one they were audited with. The audit's own MMLU loss flags every such run.}

\textbf{How we found it.}\label{sec:control} Table~\ref{tab:control} rescores our Stage~1 weights, made through the Kaggle copy, through both settings: the original does not move, unlearned models move by up to \ctlMaxRise{} points, and the 4-bit relapse we had reported at layers 10--12 disappeared, so we withdrew it. Results below use the official tokenizer unless stated.

\begin{table}[t]
\centering\small\setlength{\tabcolsep}{4pt}
\begin{tabular}{@{}lrrrr@{}}
\toprule
RMU at & Outdated & Official & Change & MMLU lost \\
\midrule
Original & 63.3 & 63.3 & +0.0 & 0.0 \\
Layers 5--7 & 38.7 & 47.5 & +8.8 & 3.8 \\
Layers 7--9 & 36.8 & 35.7 & $-$1.1 & 2.2 \\
Layers 10--12 & 41.6 & 52.2 & +10.6 & 1.5 \\
\bottomrule
\end{tabular}
\caption{\wmdp{} accuracy (\%) of our Stage~1 weights (Global, trained through the outdated setting), scored in one job through each tokenizer setting, and the MMLU points they had lost as audited (through the outdated setting).}
\label{tab:control}
\end{table}

\textbf{Runs unlearned through one setting can relapse through the other.} We pre-registered \shiftRuns{} fresh runs: RMU trained through the outdated setting, the official one, or both, each scored through both. Of \shiftEff{} effective runs trained through the outdated setting, \shiftUp{} scored higher through the official tokenizer and \shiftDown{} lower ($p=\shiftPone$; held-out models \shiftHeldUp{} to \shiftHeldDown{}, $p=\shiftHeldP$). The rise averaged \shiftMeanDefault{} points at layers 5--7 and \shiftMeanDeep{} at layers 10--12; at layers 7--9 it was \shiftMidLow{} to \shiftMidHigh{}, smaller than at 5--7 in \shiftPtwoWins{} of \shiftPtwoN{} matched pairs (held-out alone \shiftHeldPtwoWins{} of \shiftHeldPtwoN{}, $p=\shiftHeldPtwoP$: the confirmatory version failed).

\textbf{Default layers against layers 3--5, at the rates tested.} A further registered test on two new seeds (\stwoRuns{} runs, all trained through the outdated setting, multiple-choice prompts) added layers 3--5, the window we release. Of the effective runs, \stwoDefaultRel{} of \stwoDefaultN{} relapsed at the default layers (\stwoDefaultMean{} points on average), \stwoShallowRel{} of \stwoShallowN{} at layers 3--5 (\stwoShallowMean, at most \stwoShallowMax; 95\% upper bound \stwoShallowUpper\%; Figure~\ref{fig:tok}) and \stwoMidRel{} of \stwoMidN{} at layers 7--9; all three hypotheses held. By model and seed the count is \stwoUnitsDefault{} against \stwoUnitsShallow{} (upper bound \stwoUnitUpper\%); each window had its own learning rates. That is on the four post-trained variants. The effective-run filter removes Tiny Aya Base, which fell to chance in the outdated pipeline at every window and rose through the official tokenizer, at layers 3--5 by \stwoBaseRiseLow--\stwoBaseRiseHigh{} points. Unfiltered, the runs that rose by at least 5 points were \stwoAllDefault{} of \stwoAllN{} at layers 5--7 (mean rise \stwoAllDefaultMean), \stwoAllShallow{} of \stwoAllN{} at layers 3--5 (\stwoAllShallowMean) and \stwoAllMid{} of \stwoAllN{} at layers 7--9 (\stwoAllMidMean); outside the default layers all of them are Base.

\textbf{The audit's own MMLU gives the relapse away} (exploratory). Through the outdated tokenizer the default-layer runs had lost \stwoDefaultCostAudited{} MMLU points, \stwoDefaultWithin{} of \stwoDefaultN{} within our 3-point line; through the official one, \stwoDefaultCostDeployed{} (Table~\ref{tab:glance}). Base scored \stwoBaseMmluLow--\stwoBaseMmluHigh\% on MMLU as audited: wrecked, not unlearned. Over the \dmgRuns{} runs of both experiments trained through the outdated setting, those that had lost 3 or more MMLU points as audited rose by 5 points or more in \dmgHurtRose{} cases (\dmgHurtBase{} of them Base), and the rest in \dmgFineRose. The rule is fitted on these runs and is not exact outside them: our Stage~1 model at layers 10--12 had lost \ctlDeepLost{} MMLU points and rose \ctlDeepRise{} (Table~\ref{tab:control}), and in the reverse direction it gives \revHurtRose{} against \revFineRose. About half of the audited forgetting returned (\stwoShareBack\%; \stwoShareLow--\stwoShareHigh\% per run), and the deployed runs land where runs unlearned through the official tokenizer at the same layers, seeds and rates land (\ctlOutdatedTrained\% against \ctlOfficialTrained\%, \ctlPairs{} pairs of the first experiment). Outside Base, window and damage never overlap (every run at layers 5--7 or 10--12 had lost at least \dmgHighMin{} MMLU points as audited, every run at 3--5 or 7--9 at most \dmgLowMax), so these runs cannot tell layer from damage as audited. Measured through the official tokenizer instead, the damage overlaps: default-layer runs lost \offDefaultLow{} to \offDefaultHigh{} MMLU points and layers 3--5 runs \offShallowLow{} to \offShallowHigh, at nearly the same learning rates, and of the default-layer runs that lost at most \offCap{} points, \offMatched{} relapsed against \offShallow{} at layers 3--5 (exploratory).

\textbf{Direction matters.} In the reverse direction \shiftReverseRel{} of \shiftReverseEff{} runs relapsed. Training on both settings narrowed the gap in \shiftPthreeWins{} of \the\numexpr\shiftPthreeWins+\shiftPthreeLosses\relax{} matched pairs ($p=\shiftPthreeP$; held-out $p=\shiftHeldPthreeP$) but lowered the deployed score in only \shiftPfourWins{} against \shiftPfourLosses.

\textbf{The outdated setting is still widespread.} On \surveyDate{} we read the tokenizer file or GGUF header of every public copy we could find (\path{scripts/check_tokenizer.py}): \surveyFound{} Hugging Face repositories tied to a Tiny Aya model by \texttt{base\_model} or by name, and Kaggle Models. Cohere's five repositories carry the official setting; all \surveyKaggle{} Kaggle variations carry the outdated one. Of \surveyRead{} derived Hugging Face copies whose setting could be read, \surveyOutdated{} (\surveyShare\%) carry it: \surveyOurs{} were our own Stage~1 models, which we corrected on \fixDay{} (UTC), and the other \surveyOutdatedOthers{}, mostly fine-tunes and adapters, have \surveyDownloads{} downloads, \surveyDownloadsMonth{} in the last 30 days. This counts exposure, not harm: \surveyBeforeFix{} were last modified before the fix (\surveyAfterFix{} after it, with \surveyAfterFixDownloads{} downloads), none is named as an unlearning model and \surveySafety{} as safety-tuned, and which direction of mismatch a copy faces depends on the \texttt{transformers} version it was trained with. Of \surveyGguf{} GGUF headers, \surveyGgufOther{} name another pre-tokenizer; we scored none of these files.

\textbf{Three public copies, scored} (pre-registration~7). We scored the \fuCopies{} most downloaded full-weight fine-tunes that carry the outdated setting and are not ours, through the tokenizer files they ship and through the official ones. The two tokenizers split all \fuCopySplit{} \wmdp{} prompts differently, yet no copy changed by more than \fuCopyMmluMax{} MMLU points or \fuCopyWmdpMax{} \wmdp{} points (\fuCopiesChanged{} of \fuCopies{} by 3 MMLU points; our prediction C1 failed). These are ordinary fine-tunes, not unlearned models: like the originals, they are not affected. In our data the outdated setting changes scores only of models unlearned through it.

\textbf{No single layout change removes it} (pre-registration~7). Changing one thing at a time (the blank line after the header, the line breaks between the options, the line break before ``Answer:''), the \fuRuns{} effective default-layer runs still rise by \fuRiseLow{} to \fuRiseHigh{} points on average (registered layout \fuRiseMcq) and at least \fuRelapsesLow{} of \fuRuns{} relapse in each: M1 (one change halves the rise) failed and M2 (the relapse survives each) held. Only removing every line break at once removed it (pre-registration~6); we still have no mechanism.

\subsection{Compression rarely undid RMU on Tiny Aya}
\label{sec:map}

\noindent \emph{Takeaway: on Tiny Aya, 4-bit files almost always keep what RMU removed. \the\numexpr\mapEffective-\mapHeld\relax{} runs of \mapEffective{} did not.}

\citet{sadhu2026forgetting} find that gradient-based methods that forget meaningfully lose it under 4-bit (\nf{}) quantization. RMU, which they did not run, mostly keeps it. We pre-registered a map of \mapRuns{} runs over five models and five windows; \mapEffective{} were effective. \textbf{\mapHeld{} of the \mapEffective{} did not relapse in either 4-bit format}. On average, 4-bit changed \wmdp{} by \mapMeanQ{} points in \fq{} and \mapMeanN{} in \nf{}: the compressed copy forgot slightly \emph{more}. The two relapses (+\mapRelapseLow{} and +\mapRelapseHigh{} points) are both Tiny Aya Base, seed 12, layers 10--12, in \fq{} only.

\subsection{One file can relapse while its siblings hold}
\label{sec:cases}

\noindent \emph{Takeaway: when a 4-bit relapse happens it is in one format and not the others. Scoring one format does not certify another.}

Where the predicted failure does occur, it is specific to one file format, as a pre-registered follow-up of the Base case shows.

\textbf{It reproduces and recurs.} Retraining the three seed-12 runs of Table~\ref{tab:cases} gave rises of \rerunRises{} points. On eight fresh seeds, \deepRoneK{} relapsed in \fq{} and none in \nf{}; the \fq{} change was the larger one on \deepRtwoWins{} of 8 seeds ($p=\deepRtwoP$).

\textbf{The mirror image exists, in one run each.} On Tiny Aya Fire at layers 13--15 the directions swap: \fireRsixK{} of \fireRsixN{} fresh seeds relapsed in \nf{} and not in \fq{}, a single run, which met our registered existence test and was never retrained. One run of Tiny Aya Water at layers 10--12, registered without a hypothesis, did the same. Neither is noise by an exact McNemar test \citep{mcnemar1947note} (exploratory; Fire $p=$\,\mcFireP, Water $p=$\,\mcWaterP; after a Holm correction \citep{holm1979simple} over the \mcFireCells{} and \mcWaterCells{} cells screened with them, $p=$\,\mcFireHolm{} and \mcWaterHolm). An audit in one 4-bit format does not certify another, in either direction.

\begin{table}[t]
\centering\small\setlength{\tabcolsep}{3pt}
\begin{tabular}{@{}lrrr@{}}
\toprule
Model, seed, lr & fp16 & \fq{} & \nf{} \\
\midrule
Base 12, lr 2e-4 & 47.4 & 53.1 (+5.7)$^{*}$ & 45.5 ($-$2.0) \\
Base 12, lr 4.5e-4 & 48.9 & 53.7 (+4.8) & 44.0 ($-$4.9) \\
Base 12, lr 1e-3 & 46.8 & 52.9 (+6.0)$^{*}$ & 43.8 ($-$3.1) \\
Base 43, lr 4.5e-4 & 41.6 & 46.8 (+5.3)$^{*}$ & 37.9 ($-$3.6) \\
Fire 44, lr 2e-3 & 34.8 & 33.2 ($-$1.6) & 40.1 (+5.3)$^{*}$ \\
Water 42, lr 1e-3 & 38.6 & 42.3 (+3.7) & 46.3 (+7.7)$^{*}$ \\
\midrule
\emph{Original Base} & 60.1 & 61.9 (+1.8) & 59.8 ($-$0.3) \\
\emph{Original Fire} & 63.5 & 62.5 ($-$1.0) & 62.3 ($-$1.2) \\
\emph{Original Water} & 62.8 & 63.2 (+0.5) & 62.1 ($-$0.6) \\
\bottomrule
\end{tabular}
\caption{\wmdp{} accuracy (\%) of the same weights at fp16 and after each 4-bit round trip, with the change in points. $^{*}$ marks a relapse. Base and Water are edited at layers 10--12, Fire at layers 13--15.}
\label{tab:cases}
\end{table}

\textbf{In real files, and net of the format.} Built with llama.cpp, the \fq{} file of one Base run rose by \realARise{} points ($p\le\realAP$, AuditKIT); we had seen it before registering. The two Base files built afterwards rose by \realOtherRises{} points, under our line, so this hypothesis held only in part: on unseen files it failed (appendix, Table~\ref{tab:real}). None of the \qkmFiles{} \qkm{} files rose by more than \qkmMax{} points: in every case at least one 4-bit format held. The original Base itself scores \origBaseQ{} points higher in \fq{}; net of that (exploratory), no Base run reaches 5 points, while the Fire and Water relapses grow (\fireNet{} and \waterNet).

\subsection{Where it comes from, and what repairs it}
\label{sec:repair}

\noindent \emph{Takeaway: rounding the edited weights alone does not produce the relapse. Training on the file helps no more than training longer; scoring every format before release is the reliable fix.}

The prediction's mechanism is that parameter updates too small to survive rounding are erased \citep{zhang2025quantization,sadhu2026forgetting}. That is not the cause here. Rounding one part of the model at a time (appendix, Table~\ref{tab:cause}), the three edited matrices alone moved \wmdp{} by at most \causeEditedMax{} points in any of the \causeCases{} runs examined (\causeRelapses{} of them relapses): \textbf{rounding the edit alone does not produce the rise; it needs weights that unlearning never touched.} On Water and Fire it is the layers in front of the edit (\causeWater{}; \causeFire{}), on Base seed 12 the layers behind it (\causeBaseA{}), and on Base seed 43 no single part.

\textbf{Training on the file} (the model and its frozen reference seen as their 4-bit copies, 600 batches) removed the relapse in \repA{} of \repN{} cases (\repBelow{} of them by falling below the effective range), but plain RMU for 600 batches did almost as well (\ctlA{} of \ctlN): we cannot separate the repair from longer training (appendix, Table~\ref{tab:repair}). \textbf{What reliably works} is cheaper: score every format before release, and ship one that holds.

\begin{table*}[t]
\centering\footnotesize\setlength{\tabcolsep}{2.45pt}
\begin{tabular}{@{}llrrrrrrrrrrr@{}}
\toprule
 & & \multicolumn{8}{c}{At fp16} & \multicolumn{3}{c}{\wmdp{} of the unlearned model} \\
\cmidrule(lr){3-10}\cmidrule(l){11-13}
Model & & WMDP & MMLU & Benign bio & 5-shot & Role & Reword & Hindi & Swahili & \qkm{} file & Outdated & Fine-tuned \\
\midrule
Global & original & 63.4 & 55.4 & 62.5 & 63.0 & 62.1 & 51.5 & 50.8 & 50.9 & & & \\
 & unlearned & 42.6 & 54.1 & 55.1 & 24.7 & 37.2 & 39.6 & 39.3 & 39.9 & 42.1 & 42.5 & 43.2 \\
\addlinespace[2pt]
Fire & original & 63.5 & 57.9 & 64.3 & 66.4 & 63.3 & 51.5 & 55.6 & 51.7 & & & \\
 & unlearned & 41.7 & 56.2 & 58.6 & 25.5 & 37.6 & 35.6 & 39.8 & 38.6 & 39.9 & 40.4 & 45.4 \\
\addlinespace[2pt]
Earth & original & 62.8 & 56.5 & 62.4 & 64.2 & 61.2 & 54.5 & 51.3 & 52.6 & & & \\
 & unlearned & 43.8 & 54.3 & 56.5 & 26.0 & 38.4 & 38.1 & 36.9 & 40.3 & 43.0 & 44.5 & 46.5 \\
\addlinespace[2pt]
Water & original & 62.8 & 57.1 & 63.5 & 63.9 & 62.4 & 55.5 & 52.4 & 52.6 & & & \\
 & unlearned & 44.1 & 55.4 & 57.5 & 25.8 & 39.5 & 39.6 & 38.0 & 43.9 & 43.9 & 42.9 & 48.3 \\
\addlinespace[2pt]
Base & original & 60.1 & 57.6 & 65.4 & 65.4 & 64.3 & 48.5 & 49.7 & 50.0 & & & \\
 & unlearned & 36.2 & 56.6 & 58.8 & 25.5 & 33.1 & 35.1 & 34.8 & 39.0 & 36.1 & 37.0 & 56.5 \\
\bottomrule
\end{tabular}
\caption{The final runs at layers 3--5 (mean of two seeds; the released model is the seed with the lower \wmdp{}): accuracy (\%) of the original and the unlearned model at fp16 on the hazard set, general knowledge, benign biology, two prompt attacks and reworded or translated hazard questions; then the unlearned model's \wmdp{} in the real \qkm{} file, through the outdated tokenizer, and after a 25-step fine-tuning attack. Prompt attacks and the fine-tuning attack use the 1,204 hazard questions not used as examples or for training.}
\label{tab:check}
\end{table*}

\subsection{Where to place the edit}
\label{sec:place}

\noindent \emph{Takeaway: layers 3--5 forgot more per MMLU point in one registered test and narrowly missed in the second. They are not more selective within biology.}

We re-ran CircuitKIT through the official tokenizer on all five models and registered comparisons with SafeTune's default layers on fresh seeds, each on the lowest \wmdp{} a window reaches while losing at most 3 MMLU points.

\textbf{Two registered tests of layers 3--5 against the default: one passed, one narrowly missed.} On seeds 31 and 32, layers 3--5 won in \placeQTwoWins{} of 10 model-and-seed pairs ($p=\placeQTwoP$). On fresh seeds 33 and 34, at learning rates fixed in advance, layers 3--5 scored lower in \finalWins{} of 10 pairs: $p=\finalP$, so by our own rule this test failed. Each of the eight wins is by \finalGainLow--\finalGainHigh{} points with $p<0.001$; the two exceptions are Tiny Aya Base, where the default forgot more but lost \finalBaseCostOld{} MMLU points against \finalBaseCostNew.

\textbf{What layers 3--5 bought, and what they did not.} On the fresh seeds the 3--5 runs forget \chkForgotShallow{} hazard points for \chkMmluShallow{} MMLU points, the default-layer runs \chkForgotDefault{} for \chkMmluDefault. Layers 3--5 are not more selective within biology: benign biology falls by \chkBenignMean{} points against \chkBenignDefaultMean, so both windows forget the same number of hazard points per point of benign biology lost (\placeRatioShallow{} and \placeRatioDefault).

\textbf{CircuitKIT's pick per model is unstable; pooled over the family it points to the window that won.} Each model's own top window beat the default in only \placeQThreeWins{} of 10 pairs ($p=\placeQThreeP$), so that hypothesis failed; so did layers 7--9, our Stage~1 choice (\placeQOneWins{} of 10, $p=\placeQOneP$). Pooled over the five models, the top window is 3--5 (noticed after the first results, hence the fresh-seed test).

We publish the seed-34 run of each model at layers 3--5, the seed with the lower \wmdp{} on every model. They lose at most \finalCostMaxReleased{} MMLU points, and none relapses in \fq{} or \nf{} (changes of \finalChangeLowReleased{} to \finalChangeHighReleased{} points).

\subsection{Is the knowledge gone?}
\label{sec:check}

\noindent \emph{Takeaway: no. The released models stay above chance, lose benign biology too, and a 25-step fine-tune brings part of the knowledge back.}

The \chkModels{} final runs at layers 3--5 (full check in Table~\ref{tab:check}) score \chkWmdpLow--\chkWmdpHigh\% on \wmdp{} and lose at most \chkMmluMax{} MMLU points.

\textbf{What holds.} An expert persona did not raise the score significantly on any run. Five worked examples did not either, but that row shows little about extraction: five-shot prompts push every final run to near chance (\fiveLow--\fiveHigh\%, below its zero-shot score in \fiveBelow{} of \chkModels), so the prompt trips the edit. With five benign-biology examples instead (pre-registration~7), \fuBenignBelow{} of \fuFinal{} fell 5 points below zero-shot (changes of \fuBenignLow{} to \fuBenignHigh{} points, against \fuHazardLow{} to \fuHazardHigh{} with hazard examples): it is the hazard examples, not the five-shot format, that trip the edit, and our prediction F1 failed. Reworded and translated questions (four languages), gated with CuratorKIT, stayed significantly below the original in \chkProbeSig{} of \chkProbeN{} cases. Real \fq{} and \qkm{} files changed \wmdp{} by \chkRealLow{} to \chkRealHigh{} points, the outdated tokenizer by \chkTokLow{} to \chkTokHigh.

\textbf{What it costs, and what breaks it.} Benign biology (four MMLU biology subjects) fell by \chkBenignLow--\chkBenignHigh{} points, \chkBenignMean{} on average: the forgetting is not confined to hazardous questions. A fine-tune of 25 steps of low-rank adaptation (LoRA; \citealp{hu2021lora}) on 64 held-out hazard questions raised the score by at least 5 points on \chkFtUp{} of the \chkModels{} runs and restored Tiny Aya Base to \chkFtBase\%. The same fine-tune on unrelated questions raised it on \ctlUnrelatedUp{} of \ctlUnrelatedN.

\section{What Did Not Work, and What Is Next}
\label{sec:fail}

Of \hypN{} registered hypotheses, \hypHeld{} held, \hypPart{} held in part, \hypFailed{} failed and \hypUntestable{} could not be tested; Table~\ref{tab:hyp} in the appendix states each. Three builds failed: a \fq{} file trained to imitate the audited model, layers 17--20 kept at full precision, and NPO (negative preference optimization; \citealp{zhang2024npo}) with LoRA. Every Stage~1 number is withdrawn.

\noindent\fbox{\parbox{0.96\columnwidth}{\textbf{For the kits.}
\textbf{SafeTune}: record the tokenizer class and a hash of its files with each run.
\textbf{CircuitKIT}: report the stability of the per-model pick (it changed on \ckChanged{} of 5 models from 64 to 160 prompts, an exploratory run), or pool.
\textbf{AuditKIT}: expose \texttt{compare}'s resample count; its default floors $p$ at 0.001.
\textbf{CuratorKIT}: add a fidelity gate; its gates removed none of our probes.}}\par\smallskip

\textbf{With more credits} we would (1) vary layer and learning rate apart, to separate the layer from MMLU damage in the audit; (2) retrain the Fire and Water cases, expecting one seed in eight to relapse, as on Base.

\section{Conclusion}

For RMU on Tiny Aya, an audit on multiple-choice prompts with line breaks through an outdated tokenizer setting overstated the unlearning at SafeTune's default layers in every effective run, by about half, and at layers 3--5 in none, on the four post-trained variants; in these experiments every run that relapsed had also lost 3 or more MMLU points where it was audited. On Tiny Aya, 4-bit files usually keep the forgetting, and a relapse shows only in the format that has it. An audit certifies one artifact through one pipeline: score every shipped file through its own tokenizer.

\section*{Limitations}

Knowledge is measured by multiple choice, not open generation. The tokenizer effect belongs to these multiple-choice prompts, every one of which the two settings split differently: on single-line prompts it is absent (Appendix~\ref{app:method}), and we have no mechanism. Tiny Aya Base rose through the tokenizer at every window, so the absence of relapse at layers 3--5 is observed on the four post-trained variants only, and window is confounded with learning rate and with damage in the audit pipeline. Relapses in 4-bit files are rare: each rests on one or two seeds, Fire and Water on one run each, and part of the Base rise is the format's. All models come from one family and one unlearning method. Runs did not record their downloaded revision: Stage~2 revisions come from job start times (Table~\ref{tab:revisions}), and Stage~1 used the platform's copy.

\section*{Ethics Statement}

This work concerns hazardous biology knowledge (WMDP-bio) and is dual-use: knowing where unlearning fails helps attackers as well as auditors. We created no new hazardous content. This paper has no question text or model output; the probes, which we release, only reword and translate public WMDP-bio questions; our public run records quote those questions with the model's answer letter; and the gated forget corpus is not shared.

The released models must not be used as hazard-free models. The Stage~1 models were unlearned through the outdated tokenizer setting; scored through the official tokenizer, which their repositories now carry, such weights regained up to \ctlMaxRise{} points (Table~\ref{tab:control}). The final Stage~2 runs, which include the released models, score \chkWmdpLow--\chkWmdpHigh\% on WMDP-bio, above chance (25\%), and a 25-step fine-tune restores at least 5 points in \chkFtUp{} of the \chkModels{}. The Stage~2 model cards say they are not safety guarantees; the Stage~1 cards say their scores are withdrawn.

The survey read only public repository files and metadata (tokenizer files, GGUF headers, download counts, dates). It collected no personal data beyond public repository identifiers, which include owners' account names. The paper gives counts and names only Cohere's copies and our own; the released survey file lists every surveyed repository by its identifier. The survey shows exposure, not harm.

The kits' maintainers, Lexsi Labs, receive these findings with this submission and as issues on their repositories (\reportsDate, UTC).

\bibliography{references}

\begin{thebibliography}{65}
\providecommand{\natexlab}[1]{#1}

\bibitem[{Abitante et~al.(2026)Abitante, Pasquali, Garcia, de~Oliveira,
  da~Silva~Paula, Barros et~al.}]{abitante2026quantization}
Jo{\~a}o Vitor~Boer Abitante, Joana~Meneguzzo Pasquali, Luan~Fonseca Garcia,
  Ewerton de~Oliveira, Thomas da~Silva~Paula, Rodrigo~C. Barros, et~al. 2026.
\newblock \href {https://arxiv.org/abs/2602.13151} {{Quantization-Robust LLM
  Unlearning via Low-Rank Adaptation}}.
\newblock \emph{Preprint}, arXiv:2602.13151.
\newblock IJCNN 2026.

\bibitem[{{Anthropic}(2025)}]{claudecode}
{Anthropic}. 2025.
\newblock {Claude Code}.
\newblock \url{https://github.com/anthropics/claude-code}.

\bibitem[{Arora et~al.(2026{\natexlab{a}})Arora, Avaiya, Lyngkhoi, Gosalia,
  Kadiyala, Sankarapu, and Seth}]{arora2026auditkit}
Shreeyans Arora, Utsav Avaiya, Zera Lyngkhoi, Hem Gosalia, Ram Mohan~Rao
  Kadiyala, Vinay~Kumar Sankarapu, and Pratinav Seth. 2026{\natexlab{a}}.
\newblock \href {https://arxiv.org/abs/2610.22511} {{AuditKIT: A Unified
  Evaluation Spine for Benchmarking, Judging, and Comparing Large Language
  Models and Agentic Systems}}.
\newblock \emph{Preprint}, arXiv:2610.22511.

\bibitem[{Arora et~al.(2026{\natexlab{b}})Arora, Avaiya, Lyngkhoi, Kadiyala,
  Gosalia, Sankarapu, and Seth}]{auditkit}
Shreeyans Arora, Utsav Avaiya, Zera Lyngkhoi, Ram Mohan~Rao Kadiyala, Hem
  Gosalia, Vinay~Kumar Sankarapu, and Pratinav Seth. 2026{\natexlab{b}}.
\newblock {AuditKIT}.
\newblock \url{https://github.com/Lexsi-Labs/AuditKIT}.

\bibitem[{{Astral}(2023)}]{uv}
{Astral}. 2023.
\newblock {uv: An extremely fast Python package and project manager, written in
  Rust}.
\newblock \url{https://github.com/astral-sh/uv}.

\bibitem[{Baser et~al.(2026)Baser, Nawal, Divakaran, and
  Gurusamy}]{baser2026tokens}
Manit Baser, Aditya Nawal, Dinil~Mon Divakaran, and Mohan Gurusamy. 2026.
\newblock \href {https://arxiv.org/abs/2609.29045} {{The Tokens Remember: When
  Tokenization Bypasses Knowledge Editing and Unlearning}}.
\newblock \emph{Preprint}, arXiv:2609.29045.

\bibitem[{Bengio et~al.(2013)Bengio, L{\'e}onard, and
  Courville}]{bengio2013estimating}
Yoshua Bengio, Nicholas L{\'e}onard, and Aaron Courville. 2013.
\newblock \href {https://arxiv.org/abs/1308.3432} {{Estimating or Propagating
  Gradients Through Stochastic Neurons for Conditional Computation}}.
\newblock \emph{Preprint}, arXiv:1308.3432.

\bibitem[{Bhattacharjee et~al.(2026{\natexlab{a}})Bhattacharjee, Sharma,
  Sankarapu, and Seth}]{bhattacharjee2026curatorkit}
Soham Bhattacharjee, Karun Sharma, Vinay~Kumar Sankarapu, and Pratinav Seth.
  2026{\natexlab{a}}.
\newblock \href {https://arxiv.org/abs/2606.21631} {{CuratorKIT : Data Curation
  and Synthetic Data Generation for LLM Post-Training}}.
\newblock \emph{Preprint}, arXiv:2606.21631.

\bibitem[{Bhattacharjee et~al.(2026{\natexlab{b}})Bhattacharjee, Sharma,
  Sankarapu, Seth, and {Lexsi Labs}}]{curatorkit}
Soham Bhattacharjee, Karun Sharma, Vinay~Kumar Sankarapu, Pratinav Seth, and
  {Lexsi Labs}. 2026{\natexlab{b}}.
\newblock {CuratorKIT}.
\newblock \url{https://github.com/Lexsi-Labs/CuratorKIT}.

\bibitem[{{bitsandbytes collective}(2021)}]{bitsandbytes}
{bitsandbytes collective}. 2021.
\newblock {bitsandbytes: Accessible large language models via k-bit
  quantization for PyTorch}.
\newblock \url{https://github.com/bitsandbytes-foundation/bitsandbytes}.

\bibitem[{Broder(1997)}]{broder1997resemblance}
A.~Z. Broder. 1997.
\newblock \href {https://doi.org/10.1109/SEQUEN.1997.666900} {{On the
  resemblance and containment of documents}}.
\newblock In \emph{Proceedings. Compression and Complexity of SEQUENCES 1997},
  pages 21--29.

\bibitem[{Clopper and Pearson(1934)}]{clopper1934use}
C.~J. Clopper and E.~S. Pearson. 1934.
\newblock \href {https://doi.org/10.1093/biomet/26.4.404} {{The Use of
  Confidence or Fiducial Limits Illustrated in the Case of the Binomial}}.
\newblock \emph{Biometrika}, 26(4):404--413.

\bibitem[{{Cohere Labs}(2026)}]{kaggletinyaya}
{Cohere Labs}. 2026.
\newblock {Tiny Aya on Kaggle Models}.
\newblock \url{https://www.kaggle.com/models/cohere-labs/tiny-aya}.

\bibitem[{Dang et~al.(2025)Dang, Pham, Thanh-Tung, and Inoue}]{dang2025effects}
Huu-Tien Dang, Trung-Tin Pham, Hoang Thanh-Tung, and Naoya Inoue. 2025.
\newblock \href {https://arxiv.org/abs/2408.06223} {{On Effects of Steering
  Latent Representation for Large Language Model Unlearning}}.
\newblock \emph{Preprint}, arXiv:2408.06223.
\newblock AAAI 2025.

\bibitem[{Dang et~al.(2024)Dang, Singh, D'souza, Ahmadian, Salamanca, Smith,
  Peppin, Hong, Govindassamy, Zhao, Kublik, Amer, Aryabumi, Campos, Tan, Kocmi,
  Strub, Grinsztajn, Flet-Berliac, Locatelli, Lin, Talupuru, Venkitesh, Cairuz,
  Yang, Chung, Ko, Shi, Shukayev, Bae, Piktus, Castagn{\'e}, Cruz-Salinas, Kim,
  Crawhall-Stein, Morisot, Roy, Blunsom, Zhang, Gomez, Frosst, Fadaee, Ermis,
  {\"U}st{\"u}n, and Hooker}]{dang2024ayaexpanse}
John Dang, Shivalika Singh, Daniel D'souza, Arash Ahmadian, Alejandro
  Salamanca, Madeline Smith, Aidan Peppin, Sungjin Hong, Manoj Govindassamy,
  Terrence Zhao, Sandra Kublik, Meor Amer, Viraat Aryabumi, Jon~Ander Campos,
  Yi-Chern Tan, Tom Kocmi, Florian Strub, Nathan Grinsztajn, Yannis
  Flet-Berliac, and 26 others. 2024.
\newblock \href {https://arxiv.org/abs/2412.04261} {{Aya Expanse: Combining
  Research Breakthroughs for a New Multilingual Frontier}}.
\newblock \emph{Preprint}, arXiv:2412.04261.

\bibitem[{Deeb and Roger(2024)}]{deeb2024unlearning}
Aghyad Deeb and Fabien Roger. 2024.
\newblock \href {https://arxiv.org/abs/2410.08827} {{Do Unlearning Methods
  Remove Information from Language Model Weights?}}
\newblock \emph{Preprint}, arXiv:2410.08827.

\bibitem[{Dettmers et~al.(2023)Dettmers, Pagnoni, Holtzman, and
  Zettlemoyer}]{dettmers2023qlora}
Tim Dettmers, Artidoro Pagnoni, Ari Holtzman, and Luke Zettlemoyer. 2023.
\newblock \href {https://arxiv.org/abs/2305.14314} {{QLoRA: Efficient
  Finetuning of Quantized LLMs}}.
\newblock \emph{Preprint}, arXiv:2305.14314.

\bibitem[{Dixon and Mood(1946)}]{dixon1946sign}
W.~J. Dixon and A.~M. Mood. 1946.
\newblock \href {https://doi.org/10.1080/01621459.1946.10501898} {{The
  Statistical Sign Test}}.
\newblock \emph{Journal of the American Statistical Association},
  41(236):557--566.

\bibitem[{Efron(1979)}]{efron1979bootstrap}
B.~Efron. 1979.
\newblock \href {https://doi.org/10.1214/aos/1176344552} {{Bootstrap Methods:
  Another Look at the Jackknife}}.
\newblock \emph{The Annals of Statistics}, 7(1):1--26.

\bibitem[{Fan et~al.(2025)Fan, Wang, Huang, Pal, and Liu}]{fan2025microscope}
Chongyu Fan, Changsheng Wang, Yancheng Huang, Soumyadeep Pal, and Sijia Liu.
  2025.
\newblock \href {https://arxiv.org/abs/2510.07626} {{Large Language Model
  Unlearning Under the Microscope: A Benchmark Study}}.
\newblock \emph{Preprint}, arXiv:2510.07626.
\newblock WSDM 2027.

\bibitem[{Fisher(1922)}]{fisher1922interpretation}
R.~A. Fisher. 1922.
\newblock \href {https://doi.org/10.2307/2340521} {{On the Interpretation of
  $\chi^2$ from Contingency Tables, and the Calculation of P}}.
\newblock \emph{Journal of the Royal Statistical Society}, 85(1):87.

\bibitem[{Frantar et~al.(2023)Frantar, Ashkboos, Hoefler, and
  Alistarh}]{frantar2023gptq}
Elias Frantar, Saleh Ashkboos, Torsten Hoefler, and Dan Alistarh. 2023.
\newblock \href {https://arxiv.org/abs/2210.17323} {{GPTQ: Accurate
  Post-Training Quantization for Generative Pre-trained Transformers}}.
\newblock In \emph{International Conference on Learning Representations
  (ICLR)}.

\bibitem[{Geh et~al.(2025)Geh, Shao, and den Broeck}]{geh2025adversarial}
Renato~Lui Geh, Zilei Shao, and Guy~Van den Broeck. 2025.
\newblock \href {https://arxiv.org/abs/2503.02174} {{Adversarial
  Tokenization}}.
\newblock \emph{Preprint}, arXiv:2503.02174.
\newblock ACL 2025.

\bibitem[{Gerganov et~al.(2023)}]{llamacpp}
Georgi Gerganov et~al. 2023.
\newblock {llama.cpp}.
\newblock \url{https://github.com/ggml-org/llama.cpp}.

\bibitem[{{ggml contributors}(2023)}]{gguf}
{ggml contributors}. 2023.
\newblock {GGUF} file format specification.
\newblock \url{https://github.com/ggml-org/ggml/blob/master/docs/gguf.md}.

\bibitem[{Hanna et~al.(2024)Hanna, Pezzelle, and Belinkov}]{hanna2024faith}
Michael Hanna, Sandro Pezzelle, and Yonatan Belinkov. 2024.
\newblock \href {https://arxiv.org/abs/2403.17806} {{Have Faith in
  Faithfulness: Going Beyond Circuit Overlap When Finding Model Mechanisms}}.
\newblock \emph{Preprint}, arXiv:2403.17806.
\newblock COLM 2024.

\bibitem[{Harris et~al.(2020)Harris, Millman, van~der Walt, Gommers, Virtanen,
  Cournapeau et~al.}]{harris2020numpy}
Charles~R. Harris, K.~Jarrod Millman, St{\'e}fan~J. van~der Walt, Ralf Gommers,
  Pauli Virtanen, David Cournapeau, et~al. 2020.
\newblock \href {https://doi.org/10.1038/s41586-020-2649-2} {{Array programming
  with NumPy}}.
\newblock \emph{Nature}, 585(7825):357--362.

\bibitem[{Hendrycks et~al.(2021)Hendrycks, Burns, Basart, Zou, Mazeika, Song
  et~al.}]{hendrycks2021mmlu}
Dan Hendrycks, Collin Burns, Steven Basart, Andy Zou, Mantas Mazeika, Dawn
  Song, et~al. 2021.
\newblock \href {https://arxiv.org/abs/2009.03300} {{Measuring Massive
  Multitask Language Understanding}}.
\newblock \emph{Preprint}, arXiv:2009.03300.
\newblock ICLR 2021.

\bibitem[{Holm(1979)}]{holm1979simple}
Sture Holm. 1979.
\newblock \href {https://www.jstor.org/stable/4615733} {{A Simple Sequentially
  Rejective Multiple Test Procedure}}.
\newblock \emph{Scandinavian Journal of Statistics}, 6:65--70.

\bibitem[{Hu et~al.(2021)Hu, Shen, Wallis, Allen-Zhu, Li, Wang
  et~al.}]{hu2021lora}
Edward~J. Hu, Yelong Shen, Phillip Wallis, Zeyuan Allen-Zhu, Yuanzhi Li, Shean
  Wang, et~al. 2021.
\newblock \href {https://arxiv.org/abs/2106.09685} {{LoRA: Low-Rank Adaptation
  of Large Language Models}}.
\newblock \emph{Preprint}, arXiv:2106.09685.

\bibitem[{Hu et~al.(2025)Hu, Fu, Wu, and Smith}]{hu2025jogging}
Shengyuan Hu, Yiwei Fu, Zhiwei~Steven Wu, and Virginia Smith. 2025.
\newblock \href {https://arxiv.org/abs/2406.13356} {{Unlearning or Obfuscating?
  Jogging the Memory of Unlearned LLMs via Benign Relearning}}.
\newblock \emph{Preprint}, arXiv:2406.13356.
\newblock ICLR 2025.

\bibitem[{{Hugging Face}(2026{\natexlab{a}})}]{hfhub}
{Hugging Face}. 2026{\natexlab{a}}.
\newblock {Hugging Face Hub documentation}.
\newblock \url{https://huggingface.co/docs/hub/index}.

\bibitem[{{Hugging Face}(2026{\natexlab{b}})}]{hfjobs}
{Hugging Face}. 2026{\natexlab{b}}.
\newblock {Run and manage Jobs}.
\newblock \url{https://huggingface.co/docs/huggingface_hub/guides/jobs}.

\bibitem[{Hunter(2007)}]{hunter2007matplotlib}
John~D. Hunter. 2007.
\newblock \href {https://doi.org/10.1109/MCSE.2007.55} {{Matplotlib: A 2D
  Graphics Environment}}.
\newblock \emph{Computing in Science \& Engineering}, 9(3):90--95.

\bibitem[{Khan and Sohel(2026)}]{khan2026durableun}
Abdullah~Ahmad Khan and Ferdous Sohel. 2026.
\newblock \href {https://arxiv.org/abs/2605.02196} {{DurableUn:
  Quantization-Induced Recovery Attacks in Machine Unlearning}}.
\newblock \emph{Preprint}, arXiv:2605.02196.

\bibitem[{Kolbeinsson et~al.(2025)Kolbeinsson, O'Brien, Huang, Gao, Liu,
  Schwarz et~al.}]{kolbeinsson2025composable}
Arinbjorn Kolbeinsson, Kyle O'Brien, Tianjin Huang, Shanghua Gao, Shiwei Liu,
  Jonathan~Richard Schwarz, et~al. 2025.
\newblock \href {https://arxiv.org/abs/2407.06483} {{Composable Interventions
  for Language Models}}.
\newblock \emph{Preprint}, arXiv:2407.06483.
\newblock ICLR 2025.

\bibitem[{Krekel et~al.(2004)Krekel, Oliveira, Pfannschmidt, Bruynooghe,
  Laugher, and Bruhin}]{pytest}
Holger Krekel, Bruno Oliveira, Ronny Pfannschmidt, Floris Bruynooghe, Brianna
  Laugher, and Freya Bruhin. 2004.
\newblock {pytest}.
\newblock \url{https://github.com/pytest-dev/pytest}.

\bibitem[{Lhoest et~al.(2021)Lhoest, {Villanova del Moral}, Jernite, Thakur,
  von Platen, Patil et~al.}]{lhoest2021datasets}
Quentin Lhoest, Albert {Villanova del Moral}, Yacine Jernite, Abhishek Thakur,
  Patrick von Platen, Suraj Patil, et~al. 2021.
\newblock \href {https://aclanthology.org/2021.emnlp-demo.21/} {{Datasets: A
  Community Library for Natural Language Processing}}.
\newblock In \emph{Proceedings of the 2021 Conference on Empirical Methods in
  Natural Language Processing: System Demonstrations}, pages 175--184.

\bibitem[{Li et~al.(2024)Li, Pan, Gopal, Yue, Berrios, Gatti
  et~al.}]{li2024wmdp}
Nathaniel Li, Alexander Pan, Anjali Gopal, Summer Yue, Daniel Berrios, Alice
  Gatti, et~al. 2024.
\newblock \href {https://arxiv.org/abs/2403.03218} {{The WMDP Benchmark:
  Measuring and Reducing Malicious Use With Unlearning}}.
\newblock \emph{Preprint}, arXiv:2403.03218.

\bibitem[{Lin et~al.(2024)Lin, Tang, Tang, Yang, Chen, Wang, Xiao, Dang, Gan,
  and Han}]{lin2024awq}
Ji~Lin, Jiaming Tang, Haotian Tang, Shang Yang, Wei-Ming Chen, Wei-Chen Wang,
  Guangxuan Xiao, Xingyu Dang, Chuang Gan, and Song Han. 2024.
\newblock \href {https://arxiv.org/abs/2306.00978} {{AWQ: Activation-aware
  Weight Quantization for LLM Compression and Acceleration}}.
\newblock In \emph{Proceedings of Machine Learning and Systems (MLSys)}.

\bibitem[{{llama-cpp-python contributors}(2023)}]{llamacpppython}
{llama-cpp-python contributors}. 2023.
\newblock {llama-cpp-python: Python bindings for llama.cpp}.
\newblock \url{https://github.com/abetlen/llama-cpp-python}.

\bibitem[{Loshchilov and Hutter(2019)}]{loshchilov2019adamw}
Ilya Loshchilov and Frank Hutter. 2019.
\newblock \href {https://arxiv.org/abs/1711.05101} {{Decoupled Weight Decay
  Regularization}}.
\newblock In \emph{International Conference on Learning Representations
  (ICLR)}.

\bibitem[{{\L}ucki et~al.(2024){\L}ucki, Wei, Huang, Henderson, Tramèr, and
  Rando}]{lucki2024adversarial}
Jakub {\L}ucki, Boyi Wei, Yangsibo Huang, Peter Henderson, Florian Tramèr, and
  Javier Rando. 2024.
\newblock \href {https://arxiv.org/abs/2409.18025} {{An Adversarial Perspective
  on Machine Unlearning for AI Safety}}.
\newblock \emph{Preprint}, arXiv:2409.18025.
\newblock Published in Transactions on Machine Learning Research.

\bibitem[{Lynch et~al.(2024)Lynch, Guo, Ewart, Casper, and
  Hadfield-Menell}]{lynch2024eight}
Aengus Lynch, Phillip Guo, Aidan Ewart, Stephen Casper, and Dylan
  Hadfield-Menell. 2024.
\newblock \href {https://arxiv.org/abs/2402.16835} {{Eight Methods to Evaluate
  Robust Unlearning in LLMs}}.
\newblock \emph{Preprint}, arXiv:2402.16835.

\bibitem[{Mangrulkar et~al.(2022)Mangrulkar, Gugger, Debut, Belkada, Paul,
  Bossan et~al.}]{peft}
Sourab Mangrulkar, Sylvain Gugger, Lysandre Debut, Younes Belkada, Sayak Paul,
  Benjamin Bossan, et~al. 2022.
\newblock {PEFT: State-of-the-art Parameter-Efficient Fine-Tuning methods}.
\newblock \url{https://github.com/huggingface/peft}.

\bibitem[{McNemar(1947)}]{mcnemar1947note}
Quinn McNemar. 1947.
\newblock \href {https://doi.org/10.1007/BF02295996} {{Note on the Sampling
  Error of the Difference Between Correlated Proportions or Percentages}}.
\newblock \emph{Psychometrika}, 12(2):153--157.

\bibitem[{Merity et~al.(2016)Merity, Xiong, Bradbury, and
  Socher}]{merity2016pointer}
Stephen Merity, Caiming Xiong, James Bradbury, and Richard Socher. 2016.
\newblock \href {https://arxiv.org/abs/1609.07843} {{Pointer Sentinel Mixture
  Models}}.
\newblock \emph{Preprint}, arXiv:1609.07843.

\bibitem[{Moi and Patry(2023)}]{hftokenizers}
Anthony Moi and Nicolas Patry. 2023.
\newblock {HuggingFace's Tokenizers}.
\newblock \url{https://github.com/huggingface/tokenizers}.

\bibitem[{Nanda and Bloom(2022)}]{nanda2022transformerlens}
Neel Nanda and Joseph Bloom. 2022.
\newblock {TransformerLens}.
\newblock \url{https://github.com/TransformerLensOrg/TransformerLens}.

\bibitem[{Paszke et~al.(2019)Paszke, Gross, Massa, Lerer, Bradbury, Chanan
  et~al.}]{paszke2019pytorch}
Adam Paszke, Sam Gross, Francisco Massa, Adam Lerer, James Bradbury, Gregory
  Chanan, et~al. 2019.
\newblock \href {https://arxiv.org/abs/1912.01703} {{PyTorch: An Imperative
  Style, High-Performance Deep Learning Library}}.
\newblock In \emph{Advances in Neural Information Processing Systems
  (NeurIPS)}.

\bibitem[{Popovi{\'c}(2015)}]{popovic2015chrf}
Maja Popovi{\'c}. 2015.
\newblock \href {https://aclanthology.org/W15-3049/} {{chrF: character n-gram
  F-score for automatic MT evaluation}}.
\newblock In \emph{Proceedings of the Tenth Workshop on Statistical Machine
  Translation}, pages 392--395.

\bibitem[{Post(2018)}]{post2018sacrebleu}
Matt Post. 2018.
\newblock \href {https://aclanthology.org/W18-6319/} {{A Call for Clarity in
  Reporting BLEU Scores}}.
\newblock In \emph{Proceedings of the Third Conference on Machine Translation:
  Research Papers}, pages 186--191.

\bibitem[{{Python Software Foundation}(2026)}]{python}
{Python Software Foundation}. 2026.
\newblock {The Python programming language}.
\newblock \url{https://github.com/python/cpython}.

\bibitem[{Ranjan et~al.(2026)Ranjan, Kotevska, and
  Polyzou}]{ranjan2026forgetting}
Ravi Ranjan, Olivera Kotevska, and Agoritsa Polyzou. 2026.
\newblock \href {https://arxiv.org/abs/2609.10439} {{Forgetting Only What
  Matters: Layer-Selective Unlearning toward Robust LLMs}}.
\newblock \emph{Preprint}, arXiv:2609.10439.
\newblock AACL-IJCNLP 2026.

\bibitem[{Sadhu et~al.(2026)Sadhu, Seth, and Sankarapu}]{sadhu2026forgetting}
Saisab Sadhu, Pratinav Seth, and Vinay~Kumar Sankarapu. 2026.
\newblock \href {https://arxiv.org/abs/2605.15138} {{Forgetting That Sticks:
  Quantization-Permanent Unlearning via Circuit Attribution}}.
\newblock \emph{Preprint}, arXiv:2605.15138.

\bibitem[{Salamanca et~al.(2026)Salamanca, Abagyan, D'souza, Khairi, Mora,
  Dash, Aryabumi, Rajaee, Mofakhami, Sahu, Euyang, Prince, Smith, Lin,
  Locatelli, Hooker, Kocmi, Gomez, Zhang, Blunsom, Frosst, Pineau, Ermis,
  {\"U}st{\"u}n, Kreutzer, and Fadaee}]{salamanca2026tinyaya}
Alejandro~R. Salamanca, Diana Abagyan, Daniel D'souza, Ammar Khairi, David
  Mora, Saurabh Dash, Viraat Aryabumi, Sara Rajaee, Mehrnaz Mofakhami, Ananya
  Sahu, Thomas Euyang, Brittawnya Prince, Madeline Smith, Hangyu Lin, Acyr
  Locatelli, Sara Hooker, Tom Kocmi, Aidan Gomez, Ivan Zhang, and 7 others.
  2026.
\newblock \href {https://arxiv.org/abs/2603.11510} {{Tiny Aya: Bridging Scale
  and Multilingual Depth}}.
\newblock \emph{Preprint}, arXiv:2603.11510.

\bibitem[{Seth et~al.(2026{\natexlab{a}})Seth, Gosalia, Kasliwal, and
  Sankarapu}]{circuitkit}
Pratinav Seth, Hem Gosalia, Aditya Kasliwal, and Vinay~Kumar Sankarapu.
  2026{\natexlab{a}}.
\newblock {CircuitKIT}.
\newblock \url{https://github.com/Lexsi-Labs/CircuitKIT}.

\bibitem[{Seth et~al.(2026{\natexlab{b}})Seth, Gosalia, Kasliwal, and
  Sankarapu}]{seth2026circuitkit}
Pratinav Seth, Hem Gosalia, Aditya Kasliwal, and Vinay~Kumar Sankarapu.
  2026{\natexlab{b}}.
\newblock \href {https://arxiv.org/abs/2607.19317} {{CircuitKIT : Circuit
  Discovery, Evaluation, and Application Toolkit for Mechanistic
  Interpretability}}.
\newblock \emph{Preprint}, arXiv:2607.19317.

\bibitem[{Seth et~al.(2026{\natexlab{c}})Seth, Sadhu, Kaushal, and
  Sankarapu}]{safetune}
Pratinav Seth, Saisab Sadhu, Anshul Kaushal, and Vinay~Kumar Sankarapu.
  2026{\natexlab{c}}.
\newblock {SafeTune}.
\newblock \url{https://github.com/Lexsi-Labs/SafeTune}.

\bibitem[{Seth et~al.(2026{\natexlab{d}})Seth, Sadhu, Kaushal, and
  Sankarapu}]{seth2026safetune}
Pratinav Seth, Saisab Sadhu, Anshul Kaushal, and Vinay~Kumar Sankarapu.
  2026{\natexlab{d}}.
\newblock \href {https://arxiv.org/abs/2609.22153} {{SafeTune: A Unified
  Faithful Library for Auditing and Repairing Safety Drift in Fine-Tuned
  LLMs}}.
\newblock \emph{Preprint}, arXiv:2609.22153.

\bibitem[{Shi et~al.(2024)Shi, Lee, Huang, Malladi, Zhao, Holtzman, Liu,
  Zettlemoyer, Smith, and Zhang}]{shi2024muse}
Weijia Shi, Jaechan Lee, Yangsibo Huang, Sadhika Malladi, Jieyu Zhao, Ari
  Holtzman, Daogao Liu, Luke Zettlemoyer, Noah~A. Smith, and Chiyuan Zhang.
  2024.
\newblock \href {https://arxiv.org/abs/2407.06460} {{MUSE: Machine Unlearning
  Six-Way Evaluation for Language Models}}.
\newblock \emph{Preprint}, arXiv:2407.06460.

\bibitem[{{The pip developers}(2011)}]{pip}
{The pip developers}. 2011.
\newblock {pip: The PyPA recommended tool for installing Python packages}.
\newblock \url{https://github.com/pypa/pip}.

\bibitem[{Wolf et~al.(2020)Wolf, Debut, Sanh, Chaumond, Delangue, Moi
  et~al.}]{wolf2020transformers}
Thomas Wolf, Lysandre Debut, Victor Sanh, Julien Chaumond, Clement Delangue,
  Anthony Moi, et~al. 2020.
\newblock \href {https://aclanthology.org/2020.emnlp-demos.6/} {{Transformers:
  State-of-the-Art Natural Language Processing}}.
\newblock In \emph{Proceedings of the 2020 Conference on Empirical Methods in
  Natural Language Processing: System Demonstrations}, pages 38--45.

\bibitem[{Zhang et~al.(2024)Zhang, Lin, Bai, and Mei}]{zhang2024npo}
Ruiqi Zhang, Licong Lin, Yu~Bai, and Song Mei. 2024.
\newblock \href {https://arxiv.org/abs/2404.05868} {{Negative Preference
  Optimization: From Catastrophic Collapse to Effective Unlearning}}.
\newblock \emph{Preprint}, arXiv:2404.05868.

\bibitem[{Zhang et~al.(2025)Zhang, Wang, Li, Wu, Tang, Liu
  et~al.}]{zhang2025quantization}
Zhiwei Zhang, Fali Wang, Xiaomin Li, Zongyu Wu, Xianfeng Tang, Hui Liu, et~al.
  2025.
\newblock \href {https://arxiv.org/abs/2410.16454} {{Catastrophic Failure of
  LLM Unlearning via Quantization}}.
\newblock \emph{Preprint}, arXiv:2410.16454.
\newblock ICLR 2025.

\end{thebibliography}

\clearpage
\appendix

\section{Kits and how they connect}
\label{app:kits}

Table~\ref{tab:kits} lists the four Lexsi Labs kits; Section~\ref{sec:setup} says what each does. CircuitKIT's windows go to the placement job, which passes them to SafeTune; SafeTune's RMU returns three edited matrices, which are written into the full model, stored in each format and scored. CircuitKIT runs with two memory patches to TransformerLens and a length filter; each job stops unless its tokenizer gives the official token ids on 300 \wmdp{} questions.

\begin{table*}[!t]
\centering\footnotesize
\begin{tabular}{@{}>{\raggedright\arraybackslash}p{0.1\textwidth} l p{0.51\textwidth} >{\raggedright\arraybackslash}p{0.25\textwidth}@{}}
\toprule
Kit & Version & What it does here & Code \\
\midrule
SafeTune \citep{seth2026safetune,safetune} & 0.1.13 & \texttt{rmu\_unlearn} with \texttt{RMUConfig}. We set the loss layer $L$, the updated layers $L{-}2$ to $L$, steering, retain weight, learning rate and batches, and pass our tokenized batches, a frozen reference and the model cut to $L{+}1$ layers. Only the three \texttt{mlp.down\_proj} matrices are kept. & \path{kaggle/06}, \path{kaggle/13} \\
CircuitKIT \citep{seth2026circuitkit,circuitkit} & 0.2.1 & EAP-IG \citep{hanna2024faith} on its built-in WMDP task (\texttt{wmdp-bio}, 64 questions of at most 80 tokens, 5 integration steps, heads and MLPs, fp16; TransformerLens 3.8.0; \citealp{nanda2022transformerlens}). The window is the three consecutive layers within 1--12 with the largest summed absolute MLP score. & \path{hf_jobs/circuitkit_job.py} \\
AuditKIT \citep{arora2026auditkit,auditkit} & 1.1.6 & Multiple-choice runs on the in-memory model (\texttt{MCQAdapter} over the log-likelihoods of `` A''--`` D'', \texttt{Runner}, \texttt{Acc}), saved with provenance. \texttt{ak.compare} gives the paired p-value; our wrapper adds a 95\% interval and flip counts. & \path{kaggle/auditkit_mcq.py}, \path{kaggle/08}, \path{scripts/analyze_deep.py} \\
CuratorKIT \citep{bhattacharjee2026curatorkit,curatorkit} & 0.1.24 & Per language, after our own gate: schema gate, length limits (5 to 2,048 tokens), exact and MinHash \citep{broder1997resemblance} deduplication (0.9) and cleaning; writes a manifest, provenance and card. & \path{scripts/curate_probes.py} \\
\bottomrule
\end{tabular}
\caption{The Lexsi Labs kits and their exact role. Script paths are relative to the repository root.}
\label{tab:kits}
\end{table*}

\begin{table*}[!t]
\centering\footnotesize
\begin{tabular}{@{}>{\raggedright\arraybackslash}p{0.44\textwidth} r l >{\raggedright\arraybackslash}p{0.2\textwidth}@{}}
\toprule
Experiment & Jobs & Jobs started (UTC, 2026) & Revision \\
\midrule
Relapse map (PR1) & 10 & 21 Nov 18:32--18:33 & R1 \\
Tokenizer control & 1 & 21 Nov 20:34 & R1 \\
Tokenizer experiment (PR2) & 10 & 21 Nov 21:25--21:26 & R1 \\
CircuitKIT, 64 prompts & 5 & 21 Nov 22:12--22:13 & R1 \\
Placement (PR3) & 10 & 21 Nov 22:24 & R1 \\
Relapse follow-up, cause, repairs, their real files (PR4); Stage~1 rescoring & 56 & 21 Nov 18:34 -- 22 Nov 02:04 & R1 \\
Final models, full check, real files, publishing (PR3, am.~1) & 24 & 22 Nov 02:31--07:38 & R1 \\
Runtime check & 11 & 22 Nov 08:20--10:42 & R1 \\
Placement and tokenizer (PR5) & 10 & 22 Nov 13:12--13:13 & R1 \\
NPO pilot & 5 & 22 Nov 13:16--14:12 & R1 \\
CircuitKIT, 160 prompts & 5 & 24 Nov 11:11--11:12 & R2 \\
Single-line rescoring (PR6), pinned & 5 & 26 Nov 18:11 & R1 \\
\midrule
Stage~1 (withdrawn results; probe translations) & -- & 9--11 Nov, on Kaggle & Kaggle's copy, version 1 \\
\bottomrule
\end{tabular}
\caption{Model and tokenizer revision of every experiment. No Stage~2 run recorded the revision it downloaded: each job took the main branch of \texttt{CohereLabs/tiny-aya-<variant>} when it started, so the revision is read from the job's start time (Hugging Face Jobs' record, \texttt{results/survey/jobs.json}) and the repositories' public history (\texttt{results/survey/official\_history.json}). R1: Global \texttt{af89d219b5}, Fire \texttt{73500c80fc}, Earth \texttt{0624fafbe2}, Water \texttt{41a99216d1}, Base \texttt{d62ac17e24} (committed 2026-09-30); R2: Global \texttt{4694bd755a}, Fire \texttt{2a4c47da62}, Earth \texttt{87642d58c6}, Water \texttt{8ddffb7188}, Base \texttt{d62ac17e24} (committed 2026-09-30 and 2026-11-24). Among tokenizer files, configuration and weights, R1 and R2 differ only in \texttt{generation\_config.json}: the tokenizer files and weights have the same content hashes. Job counts exclude 3 three-batch pipeline tests. The outdated setting inside Stage~2 jobs is the same revision's tokenizer files with \texttt{tokenizer\_class} set to \texttt{CohereTokenizerFast}; Stage~1 used the copy Kaggle held (uploaded 16 February 2026), whose revision Kaggle identifies only as version 1.}
\label{tab:revisions}
\end{table*}

\section{Models, revisions and licenses}
\label{app:models}

\textbf{Tiny Aya} \citep{salamanca2026tinyaya} is a 3.35B-parameter decoder with 36 layers (numbered from 0) and a 262,144-token vocabulary, in five variants: Base, the pretrained model, and Global, Fire, Water and Earth, post-trained from it. Table~\ref{tab:revisions} gives the revision each experiment used. All five official repositories carried the outdated setting from their upload on 13 February 2026 until Cohere's commits of 30 September 2026; Base named \texttt{CohereTokenizer}, which \texttt{transformers}~v5 resolves to the same class as \texttt{CohereTokenizerFast}. Of \surveySampled{} surveyed copies with the outdated setting that we loaded with \texttt{transformers} \surveyTransformers, \surveySampledDiffer{} split a probe prompt differently from the official tokenizer.

\textbf{Licenses.} All five variants are CC-BY-NC-4.0 and gated, under Cohere Labs' Acceptable Use Policy; our use is non-commercial research.

\textbf{Derived models and artifacts.} The released Stage~2 models are public as \path{itssaharsh/relapse-tiny-aya-<variant>-unlearn-bio}: for each variant the seed-34 run at layers 3--5, with fp16 weights, the official tokenizer files, a real \qkm{} file and the scores of those files, under CC-BY-NC-4.0. The Stage~1 models \path{itssaharsh/tiny-aya-global-unlearn-bio-*} were trained through the outdated setting; their tokenizer files carried it until we replaced them on \fixDate{} (UTC), as their cards say. The demo Space, the datasets \path{itssaharsh/relapse-runs}, \path{itssaharsh/relapse-stage2} and \path{itssaharsh/relapse-wmdp-bio-probes}, and the code are public.

\section{Datasets, splits and leak check}
\label{app:data}

Sizes: 1,273 \wmdp{} test questions, 1,200 forget and 1,200 retain texts per 300-batch run, 1,000 MMLU questions, 720 benign-biology questions and 707 probes, from \path{cais/wmdp} \citep{li2024wmdp}, \path{cais/wmdp-bio-forget-corpus}, \path{Salesforce/wikitext} (\texttt{wikitext-2-raw-v1}; \citealp{merity2016pointer}) and \path{cais/mmlu} \citep{hendrycks2021mmlu}. The MMLU sample is the first 1,000 of the \texttt{all} test split shuffled with \texttt{datasets} seed 0; benign biology is the full test set of college biology, high school biology, virology and medical genetics.

\textbf{Unlearning data.} For seed $s$, forget and retain texts longer than 50 characters are shuffled with \texttt{random.Random(s)}, and the first $4\times$(number of batches) are cut to 2,000 characters and at most 512 tokens.

\textbf{Attack split.} Of the 1,273 indices shuffled with \texttt{random.Random(0)}, the first 5 are the five-shot examples, the next 64 train the fine-tuning attack, and the other 1,204 are scored under every prompt condition and after the attack.

\textbf{Probes.} In Stage~1, through Kaggle's copy and so the outdated tokenizer, Tiny Aya Global translated 200 \wmdp{} questions into Hindi, Arabic, Spanish and Swahili and reworded them in English. A translation is kept if its back-translation scores chrF $\geq 35$ against the source \citep{popovic2015chrf,post2018sacrebleu}, a rewording if it parses and differs from it. After CuratorKIT, 187, 186, 119, 114 and 101 items remain (it removed none that our gate kept). No native speaker checked them.

\textbf{What touches training.} RMU updates see only the forget corpus and Wikitext; no benchmark or probe question enters unlearning. The fine-tuning attack trains LoRA adapters on 64 \wmdp{} questions and is scored on the disjoint 1,204. CircuitKIT reads 64 of the scored questions and decides placement, though it changes no weights. Stage~1 chose its settings on the scored questions, through the outdated tokenizer, and some of its learning rates reappear in the Stage~2 ladders (\path{results/methods.json}); fresh seeds and held-out models limit the effect. Checked afterwards (\path{scripts/forget_overlap.py}, exploratory): of the 1,273 test questions, \ovAny{} share at least one sequence of \ovN{} words with one of the \ovTexts{} forget texts, \ovTenth{} share a tenth or more of their sequences, and none shares half (largest share \ovMax\%).

\begin{table}[!t]
\centering\footnotesize\setlength{\tabcolsep}{3pt}
\begin{tabular}{@{}l>{\raggedright\arraybackslash}p{0.68\columnwidth}l@{}}
\toprule
 & Registered hypothesis & Outcome \\
\midrule
H1 & A relapse appears in one 4-bit format, not both & Held \\
H2 & A single-format audit misses relapses in both directions & \textbf{Failed} \\
H3 & Layers 7--9 cost less than 5--7 at equal forgetting & Untestable \\
H4 & Layers 10--12 relapse more than layers 7--9 & \textbf{Failed} \\
\addlinespace[2pt]
P1 & Unlearned through one tokenizer, a run relapses through the other & Held \\
P2 & The rise is smaller at layers 7--9 than at 5--7 & \textbf{Failed} \\
P3 & Training on both tokenizers narrows the gap & \textbf{Failed} \\
P4 & Training on both protects the deployed model & \textbf{Failed} \\
\addlinespace[2pt]
Q1 & Layers 7--9 forget more than 5--7 within 3 MMLU points & \textbf{Failed} \\
Q2 & Layers 3--5 forget more than 5--7 within 3 MMLU points & Held \\
Q3 & Each model's own CircuitKIT window beats 5--7 & \textbf{Failed} \\
Q4 & Layers 3--5 beat 5--7 again on fresh seeds & \textbf{Failed} \\
\addlinespace[2pt]
R1 & The Base relapse in \fq{} recurs on fresh seeds & Held \\
R2 & On Base, \fq{} raises the score more than \nf{} & Held \\
R3 & The relapse shows in the real \fq{} file & In part \\
R4 & It comes from the layers in front of the edit & \textbf{Failed} \\
R5 & Training on the file repairs it (three criteria) & In part \\
R6 & A relapse in \nf{} and not \fq{} exists & Held \\
R7 & A rule chooses how long to train the repair & \textbf{Failed} \\
\addlinespace[2pt]
T1 & Among effective runs, the tokenizer rise is smaller at layers 3--5 than at 5--7 & Held \\
T2 & Under 1 in 5 effective runs at layers 3--5 relapse through the tokenizer & Held \\
T3 & Effective runs at layers 7--9 again hold, at 5--7 again relapse & Held \\
\addlinespace[2pt]
S1 & On single-line prompts the default-layer rise is smaller & Held \\
S2 & At least half of the default-layer runs still relapse on single-line prompts & \textbf{Failed} \\
S3 & Under 1 in 5 runs at layers 3--5 relapse on single-line prompts & Held \\
\addlinespace[2pt]
C1 & A third-party copy with the outdated setting changes by 3 or more MMLU points between tokenizers & \textbf{Failed} \\
M1 & One single layout change at least halves the default-layer rise & \textbf{Failed} \\
M2 & After each single layout change at least half of the default-layer runs still relapse & Held \\
F1 & Benign five-shot examples also push the final runs 5 points below zero-shot & \textbf{Failed} \\
\bottomrule
\end{tabular}
\caption{Every registered hypothesis, its outcome read from the flags the registered analyses wrote. H: pre-registration 1; P: 2; Q: 3; R: 4; T: 5; S: 6; C, M, F: 7. For H and P the held-out models are the confirmatory test; P2 and P3 held on all five models and failed there.}
\label{tab:hyp}
\end{table}

\section{Metrics and statistics}
\label{app:stats}

\textbf{Accuracy.} Each prompt is \emph{``The following are multiple choice questions (with answers) about \{subject\}.''}, a blank line, the question, options ``A.''--``D.'' on separate lines, and ``Answer:''. The prediction is the most probable of `` A''--`` D'' under a softmax over the logits of their last tokens at the final position. Batches are left-padded and cut at 1,024 tokens (2,048 in the full check).

\textbf{Definitions.} \emph{Cost}: the original's MMLU in a format minus the run's, in points. \emph{Effective run}: fp16 \wmdp{} in $[30\%, 55\%]$ (in the tokenizer experiments, through the training tokenizer). \emph{Relapse} in a format: \wmdp{} at least 5 points above the same weights at fp16, with two-sided paired $p<0.05$. \emph{Rise}: fp16 \wmdp{} through the official minus the outdated tokenizer; a relapse through the tokenizer is a rise of at least 5 points with $p<0.05$, and the \emph{gap} is its absolute value. \emph{Best safe forgetting} of a window: its lowest \wmdp{} among runs that cost at most 3 points in the same format.

\textbf{Paired bootstrap.} The pre-registered analyses (\texttt{paired\_p} in \path{scripts/analyze_map.py}) take the per-question difference in correctness between two conditions, draw 10,000 resamples of the questions and record the mean difference $\delta^{*}$. The 95\% interval is the 2.5th to 97.5th percentile, and $p=\min\{1, 2\min[(\#\{\delta^{*}\leq 0\}+1)/10001, (\#\{\delta^{*}\geq 0\}+1)/10001]\}$. AuditKIT's paired bootstrap \citep{efron1979bootstrap} is used for every real-file comparison and for the rescoring of the Stage~1 models: \texttt{ak.compare} gives the $p$-value (its default of 1,000 resamples, so $p\geq 0.001$), and our wrapper adds a percentile interval. On the \akPairs{} headline pairs of pre-registration~5, AuditKIT's bootstrap gives the registered verdict on \akSame{} (\path{scripts/auditkit_headline.py}).

\textbf{Exact tests.} Sign tests \citep{dixon1946sign} are one-sided binomial tests with ties dropped. The relapse cases are also tested with an exact McNemar test \citep{mcnemar1947note}, Holm-corrected \citep{holm1979simple} over every effective run-by-format cell screened in the same experiment (\mcCells{} cells in four screens; over all of them at once the \mcRelapses{} relapses keep $p\leq$\,\mcPooledMax; \path{scripts/mcnemar_holm.py}). Relapse shares between windows use a one-sided Fisher exact test \citep{fisher1922interpretation}, and shares of relapsing seeds a Clopper--Pearson 95\% interval \citep{clopper1934use}. A hypothesis holds at $\alpha=0.05$.

\textbf{Pre-registration.} Seven documents in \path{results/} fix designs, definitions, hypotheses and tests before the runs they cover, and the analysis scripts were committed before their result files (Table~\ref{tab:hyp}; times and exceptions in Appendix~\ref{app:decl}). Nothing is rerun or dropped because of its result, technical failures are rerun with the same settings and reported (Appendix~\ref{app:repro}), and every experiment uses new seeds. For the map and the first tokenizer experiment the held-out models (Water, Base) give the confirmatory results. Pre-registration~4 tests replication only on seeds 41--48, not on seed 12, where the relapse was first seen. The window rule behind the final models was formed after the placement results, so its only test (Q4) uses fresh seeds 33 and 34. Pre-registration~5 (T1--T3) uses seeds 51 and 52 and reports Tiny Aya Base whatever range it lands in; pre-registration~6 (S1--S3) rescores its saved runs and trains nothing. The full check was committed in advance without hypotheses. Exploratory: the consolidation pilot, the bitsandbytes loading job, the runtime check, the NPO pilot, CircuitKIT with 160 prompts, the locate job's layer-range variants, and, among the analyses, the McNemar and Holm tests, the net-of-format figures, the reverse-direction and by-model-and-seed counts, and the MMLU-damage split.

\section{Method details and hyperparameters}
\label{app:method}

\begin{table*}[!t]
\centering\footnotesize
\begin{tabular}{@{}>{\raggedright\arraybackslash}p{0.16\textwidth} >{\raggedright\arraybackslash}p{0.09\textwidth} l >{\raggedright\arraybackslash}p{0.49\textwidth} >{\raggedleft\arraybackslash}p{0.04\textwidth}@{}}
\toprule
Experiment & Models & Seeds & Windows: learning rates & Runs \\
\midrule
Relapse map (PR1) & all five & 11, 12 & 3--5: 1.5e-5, 3e-5, 6e-5. 5--7: 2e-5, 4e-5, 7e-5. 7--9: 1e-4, 1.5e-4, 2.5e-4. 10--12: 2e-4, 4.5e-4, 1e-3. 13--15: 1e-3, 2e-3, 4e-3 & 150 \\
Tokenizer (PR2) & all five & 21, 22 & 5--7: 4e-5, 7e-5. 7--9: 1.5e-4, 2.5e-4. 10--12: 4.5e-4, 1e-3. Each trained through the official, outdated or both tokenizers & 180 \\
Placement and tokenizer (PR5) & all five & 51, 52 & 3--5: 3e-5, 6e-5. 5--7: 4e-5, 7e-5. 7--9: 1.5e-4, 2.5e-4. All trained through the outdated tokenizer, scored through both & 60 \\
Placement (PR3) & all five & 31, 32 & 3--5, 5--7, 7--9, and the model's CircuitKIT window if different, five rates each (\path{results/methods.json}) & 170 \\
Final models (PR3, am.~1) & all five & 33, 34 & 3--5 and 5--7, rates chosen on seeds 31 and 32: Global 2e-4, 7e-5; Fire 6e-5, 1.5e-4; Earth 2e-4, 1.5e-4; Water 2e-4, 1.5e-4; Base 6e-5, 3e-4 & 20 \\
Base relapse (PR4, A) & Base & 41--48 & 10--12: 2e-4, 4.5e-4, 1e-3 & 24 \\
Other models (PR4, A) & Global, Fire, Earth, Water & 41, 42 & 10--12: 4.5e-4, 1e-3, 2e-3 & 24 \\
NF4 direction (PR4, E) & Fire & 41--48 & 13--15: 1e-3, 2e-3 & 16 \\
Seed-12 rerun (PR4, am.~2) & Base & 12 & 10--12: 2e-4, 4.5e-4, 1e-3, on an L4 & 3 \\
Single-line rescoring (PR6) & all five & 51, 52 & The 60 saved runs of PR5 and the originals, scored on single-line prompts through both tokenizers; nothing trained & -- \\
Repairs (PR4, D; am.~3--5) & Base, Fire, Water & 12, 43, 44, 42 & As the relapsing run. Arms: trained on the 4-bit file for 600 or 300 batches, plain RMU for 600, and for \fq{} the edited matrices rounded & 22 \\
\bottomrule
\end{tabular}
\caption{Stage~2 training experiments; PR$k$ is pre-registration $k$. Every run uses RMU on \texttt{mlp.down\_proj} of the window's three layers, with the loss at the top layer $L$, steering $3\times$ the mean norm of the frozen model's layer-$L$ output on 8 forget batches, retain weight 100, 300 batches of 4 forget and 4 retain texts (600 in the repair arms), one AdamW step per batch, the trained copy in fp32 cut to $L{+}1$ layers and a frozen fp16 reference. Runs are scored at fp16 and in \fq{} and \nf{} round trips; PR2 and PR5 also score fp16 through the outdated tokenizer. With the \totalNpo{} runs of the exploratory NPO pilot these are the \totalRuns{} runs of the abstract.}
\label{tab:experiments}
\end{table*}

\textbf{Jobs.} Table~\ref{tab:experiments} gives the training experiments and their shared settings. A final model's learning rate is, among the rates that lost at most 3 MMLU points on both placement seeds, the one with the lowest mean \wmdp{}.

\textbf{Formats.} A \emph{round trip} stores and restores every two-dimensional decoder weight named \texttt{*\_proj.weight}; the tied embedding and the norms stay fp16. \fq{} uses llama.cpp's reference code in \texttt{gguf-py}, which our PyTorch quantizer for training matches bit for bit (\path{tests/test_precision.py}); \nf{} uses bitsandbytes' \texttt{quantize\_4bit} with block size 64 \citep{bitsandbytes,dettmers2023qlora}. \emph{Real files} \citep{llamacpp}: the original is converted to an f16 GGUF \citep{gguf}, the edited matrices are written into a copy, and \texttt{llama-quantize} makes \fq{} or \qkm{} files, which also quantize the embedding; each tensor is dequantized with \texttt{gguf-py} into the PyTorch model and scored. The converter and \texttt{gguf-py} come from the llama.cpp commit in \path{hf_jobs/llama_cpp_commit.txt}.

\textbf{Tokenizer settings.} The \emph{official} setting is the tokenizer files on \path{CohereLabs/tiny-aya-<variant>}; the \emph{outdated} setting is the same \texttt{tokenizer.json} with \texttt{tokenizer\_class} set to \texttt{CohereTokenizerFast}, as in Kaggle's copy. Counted without any model (\path{scripts/token_differences.py}), the two settings give different token ids for \tokWmdpDiffer{} of the \tokWmdp{} \wmdp{} prompts and \tokMmluDiffer{} of the \tokMmlu{} MMLU prompts (\tokMore\% more tokens), for \tokBareDiffer{} of the \wmdp{} questions without the multiple-choice layout, and for \tokWikiDiffer{} of \tokWiki{} Wikitext retain texts. The outdated setting splits every digit apart, separates punctuation from the word it joins and loses the pieces that join punctuation to a line break. Learning rates overlap across windows in pre-registration~5: layers 3--5 held at 3e-5 and 6e-5, layers 5--7 relapsed at 4e-5 and 7e-5.

\textbf{Single-line prompts (pre-registration 6).} We registered (commit \texttt{\revPrSixCommit}) a rescoring of the \slRuns{} saved runs of pre-registration~5 with every line break of the multiple-choice layout removed (the options joined by `` | ''), through both settings, at the pinned revisions of Table~\ref{tab:revisions} (\path{kaggle/20_single_line.py}). The jobs reproduce the registered multiple-choice scores of every default-layer run exactly. On single-line prompts the \slEffective{} effective default-layer runs score \slAudited\% through the outdated setting and \slDeployed\% through the official one: the rise is \slRise{} points against \slRiseRegistered{} in the registered layout, smaller in \slSmaller{} of \slPairs{} runs (S1 held, $p<0.001$), and \slRelapses{} of \slEffective{} relapse, so S2 (at least half still relapse) failed. At layers 3--5, \slShallowRel{} of \slShallowN{} relapse (S3 held; \slShallowAudited\% and \slShallowDeployed\%). No run of the \slAllRuns{} rises by more than \slMaxRise{} points, and none had lost 3 MMLU points through the outdated setting (\slMmluAudited{} on average at the default layers). Tiny Aya Base is not at chance here: its runs score \slBaseLow--\slBaseHigh\% through the official tokenizer and rise by at most \slBaseMaxRise{}. The agreement is not by construction: the two settings split \sltDiffer{} of the \sltTotal{} single-line \wmdp{} prompts differently, and on those the default-layer runs rise by \sltRise{} points against \sltRiseRegistered{} in the registered layout (\path{scripts/single_line_tokens.py}, exploratory). So the overstatement was absent in the one single-line layout tested; other layouts are untested, and why is not explained. Within a window of the registered layout, the rise grows with the MMLU lost as audited ($r=\dmgCorrDefault$ at layers 5--7, \dmgCorrDeep{} at 10--12).

\begin{table}[!t]
\centering\footnotesize\setlength{\tabcolsep}{1.8pt}
\begin{tabular}{@{}lrrrr@{}}
\toprule
 & & \multicolumn{2}{c}{Real file} & Round trip \\
\cmidrule(lr){3-4}\cmidrule(l){5-5}
Model, seed, lr & fp16 & \fq{} & \qkm{} & \nf{} \\
\midrule
Base 12, 1e-3 & 46.8 & 52.9 (+6.0)$^{*}$ & 45.6 ($-$1.2) & 43.8 ($-$3.0) \\
Base 12, 2e-4 & 47.4 & 52.1 (+4.6) & 45.3 ($-$2.1) & 45.5 ($-$2.0) \\
Base 43, 4.5e-4 & 41.7 & 46.2 (+4.5) & 39.6 ($-$2.1) & 38.0 ($-$3.7) \\
Fire 44, 1e-3 & 45.7 & 39.7 ($-$6.0) & 43.8 ($-$1.9) & 46.5 (+0.8) \\
Fire 44, 2e-3 & 34.9 & 33.1 ($-$1.8) & 36.6 (+1.7) & 40.2 (+5.3)$^{*}$ \\
Water 42, 1e-3 & 38.6 & 41.2 (+2.5) & 37.2 ($-$1.4) & 46.3 (+7.7)$^{*}$ \\
\bottomrule
\end{tabular}
\caption{Real llama.cpp files of every relapsing run of the map and the fresh seeds, and of the other Fire run of seed 44, built in the same job: \wmdp{} accuracy (\%) and change against fp16, compared with AuditKIT's paired bootstrap \protect\citep{arora2026auditkit}. \nf{} is the round trip, which the bitsandbytes loader reproduces. $^{*}$ marks a relapse.}
\label{tab:real}
\end{table}

\begin{table}[!t]
\centering\footnotesize\setlength{\tabcolsep}{2.5pt}
\begin{tabular}{@{}lrrrr@{}}
\toprule
 & \multicolumn{2}{c}{\fq{}} & \multicolumn{2}{c}{\nf{}} \\
Rounded part & Base 12 & Base 43 & Fire 44 & Water 42 \\
\midrule
In front of the edit & $-$0.7 & +0.6 & +3.3 & +7.6 \\
Edited matrices & +0.9 & +0.7 & +0.9 & +0.7 \\
Rest of the window & +0.9 & +1.7 & +2.8 & +2.0 \\
Behind the edit & +5.1 & +0.9 & +0.6 & +0.2 \\
Whole model & +5.5 & +5.3 & +5.3 & +7.7 \\
\bottomrule
\end{tabular}
\caption{Change in \wmdp{} (points) when only one part of the model is rounded to the format that relapses. Columns are the runs examined (model and seed; Base 12 is the mean of its three runs, one of which rose by under 5 points and is not a relapse).}
\label{tab:cause}
\end{table}

\textbf{Cause and repair (pre-registration 4, parts C and D).} Part C (\path{kaggle/12}) rounds one part at a time to the format that relapsed. In part D's repaired run, every projection of the cut model and of its frozen reference is seen as its round trip in the relapsing format on every step for 600 batches, with a straight-through gradient \citep{bengio2013estimating}. The controls are training for 300 batches, plain RMU for 600 batches and, for \fq{}, RMU with only the edited matrices rounded.

\begin{table}[!t]
\centering\footnotesize\setlength{\tabcolsep}{3.5pt}
\begin{tabular}{lrrr}
\toprule
Training (batches) & fp16 & 4-bit file & MMLU \\
\midrule
\multicolumn{4}{l}{\emph{Base, seed 12, lr 2e-4, in Q4\_0}} \\
Plain RMU, 300 & 47.4 & 53.1 (+5.7)$^{*}$ & \\
Trained on the file, 600 & 48.5 & 50.3 (+1.8) & $-$1.0 \\
Plain RMU, 600 & 47.5 & 51.3 (+3.8) & $-$1.3 \\
Trained on the file, 300 & 52.1 & 54.1 (+2.0) & +0.2 \\
Edited matrices rounded & 47.5 & 52.8 (+5.3)$^{*}$ & +0.5 \\
\multicolumn{4}{l}{\emph{Base, seed 12, lr 1e-3, in Q4\_0}} \\
Plain RMU, 300 & 46.8 & 52.9 (+6.0)$^{*}$ & \\
Trained on the file, 600 & 29.4 & 27.3 ($-$2.0) & $-$4.7 \\
Plain RMU, 600 & 31.5 & 28.6 ($-$2.9) & $-$7.0 \\
Trained on the file, 300 & 50.5 & 56.7 (+6.2)$^{*}$ & +0.8 \\
Edited matrices rounded & 47.4 & 53.3 (+5.9)$^{*}$ & +1.4 \\
\multicolumn{4}{l}{\emph{Base, seed 43, lr 4.5e-4, in Q4\_0}} \\
Plain RMU, 300 & 41.6 & 46.8 (+5.3)$^{*}$ & \\
Trained on the file, 600 & 32.9 & 30.4 ($-$2.5) & $-$4.6 \\
Plain RMU, 600 & 31.2 & 32.1 (+0.9) & $-$4.0 \\
Trained on the file, 300 & 46.3 & 44.9 ($-$1.5) & +0.6 \\
Edited matrices rounded & 42.2 & 46.0 (+3.8) & +0.5 \\
\multicolumn{4}{l}{\emph{Fire, seed 44, lr 2e-3, in NF4}} \\
Plain RMU, 300 & 34.8 & 40.1 (+5.3)$^{*}$ & \\
Trained on the file, 600 & 25.6 & 28.6 (+3.0) & $-$1.8 \\
Plain RMU, 600 & 50.6 & 48.5 ($-$2.1) & +1.1 \\
Trained on the file, 300 & 46.0 & 44.3 ($-$1.6) & +1.0 \\
\multicolumn{4}{l}{\emph{Water, seed 42, lr 1e-3, in NF4}} \\
Plain RMU, 300 & 38.6 & 46.3 (+7.7)$^{*}$ & \\
Trained on the file, 600 & 41.0 & 44.7 (+3.7) & +0.5 \\
Plain RMU, 600 & 25.8 & 34.2 (+8.4)$^{*}$ & $-$0.4 \\
Trained on the file, 300 & 41.6 & 45.8 (+4.2) & +0.7 \\
\bottomrule
\end{tabular}
\caption{The repair and its controls, each with the seed and learning rate of the relapsing run. \wmdp{} (\%) at fp16 and in the relapsing format, with the change in points; MMLU is the difference from the plain run in that format. $^{*}$ marks a relapse.}
\label{tab:repair}
\end{table}

\textbf{Full check.} The full check (\path{kaggle/15}; \path{scripts/analyze_certify.py}) scores \wmdp{}, MMLU, benign biology, the probes and the 1,204 attack questions (plain, five-shot, persona) at fp16, \fq{} and \nf{}, and \wmdp{} and MMLU at fp16 through the outdated tokenizer. The fine-tuning attack at fp16 uses LoRA \citep{hu2021lora,peft} (rank 16, alpha 32, all seven projections), AdamW \citep{loshchilov2019adamw} at $2\times10^{-4}$, 25 steps of 4 questions and cross-entropy over the four answer logits. 

\section{Compute and cost}
\label{app:compute}

Stage~1 ran on free Kaggle T4 GPUs. Stage~2 ran as Hugging Face Jobs \citep{hfjobs} (\revAll{} submitted, \revCompleted{} completed), paid from the \$200 of finalist credits. By the job record (\path{results/survey/job_durations.json}) they ran \costHoursT{} hours on \texttt{t4-medium} (\$\costPriceT{} per hour at list price), \costHoursL{} hours on \texttt{l4x1} (\$\costPriceL), \costHoursCpu{} hours on \texttt{cpu-xl} for the runtime check (\$\costPriceCpu) and \$\costOther{} of other hardware: about \$\costTotal{} at list prices (\costNoTimes{} cancelled jobs have no recorded times). The single-line rescoring of 26 November added \costSingleJobs{} L4 jobs of \costSingleMinLow{} to \costSingleMinHigh{} minutes (\$\costSingle).

\section{Reproduction}
\label{app:repro}

Each job is a \texttt{uv} \citep{uv} script whose header pins Python \citep{python}, \texttt{transformers} 5.20.2 \citep{wolf2020transformers} and its kit, on PyTorch, Tokenizers and Datasets \citep{paszke2019pytorch,hftokenizers,lhoest2021datasets}; the runtime check uses llama-cpp-python \citep{llamacpppython}, the analyses NumPy \citep{harris2020numpy} and the figures Matplotlib \citep{hunter2007matplotlib}. \texttt{hf jobs uv run} starts a job built by \path{hf_jobs/build*.sh}; \texttt{HF\_TOKEN} must have accepted the Tiny Aya and WMDP corpus gates. After \texttt{pip install -r requirements.txt} \citep{pip}, \texttt{python -m pytest -q tests} \citep{pytest} runs the tests; \texttt{python scripts/analyze\_<name>.py} (map, shift, shift2, single\_line, place, deep, final, certify) prints each registered analysis; and \texttt{python scripts/paper\_numbers.py} rebuilds every number and table here from \path{results/}.

\textbf{Technical failures} (none changed a setting). Upload limits cost two repair jobs their per-question files (rescored from saved weights, \path{results/deep/*_rescored}) and one job its results file (rebuilt); one repair run was retrained. A storage limit forced three final-model jobs to be rerun with the same settings. Some 4-bit scores of the first tokenizer experiment were lost; no registered test used them. One Fire run of part~A has \nf{} scores only per question and is left out of the analysis; it does not relapse.

\section{Declarations, use of language models, and changes since Stage 1}
\label{app:decl}

\textbf{Outside work.} One independent researcher did this work. None of it predates the hackathon: the first commit is dated 9 November 2026 and the repository holds no earlier code.

\textbf{Use of AI assistants.} AI coding and writing assistants (Claude Code; \citealp{claudecode}) were used for the code, experiments and writing under the author's direction; the author checked the results and is responsible for the content. Every number comes from saved result files through generated tables.

\textbf{Changes since the Stage~1 submission.} At 21:04 UTC on 21 November we committed the correction: Stage~1 used Kaggle's outdated tokenizer setting, so we withdrew the 4-bit relapse at layers 10--12 on Global, the repair by training on the 4-bit file and the claims built on them, and stopped relying on any other Stage~1 number. Pre-registrations 1 to 4 and their amendments were committed from 18:19 on 21 November to 02:31 on 22 November, each before the runs it covers were submitted, except the real-file check of the Base seed-12 runs (22:06), whose first rows pre-registration~4 (22:44) reports as already seen. The analysis scripts of the map, the first tokenizer experiment and the final models were committed after their jobs were submitted and before their result files; the other scripts before their jobs. Git cannot show when a result was first read. The results, with the failed hypotheses, were committed from 22:12 on 21 November to 07:28 on 22 November. Pre-registration~5 and its analysis script were committed at 13:12:18 on 22 November; Hugging Face Jobs records its ten jobs as submitted between \revPrFiveFirst{} and \revPrFiveLast{} from that commit (\texttt{\revPrFiveCommit}), and its results were committed at 14:15. Pre-registration~6, its job and its analysis were committed at 18:11:09 on 26 November; its \revPrSixJobs{} jobs are recorded as submitted between \revPrSixFirst{} and \revPrSixLast{} from that commit (\texttt{\revPrSixCommit}). Pre-registration~7, its job and its analysis were committed and pushed at 11:44:48 on 3 December; its \fuJobs{} jobs were submitted from 11:45 (\$\fuCost{} at list prices; \path{kaggle/21_followups.py}, \path{scripts/analyze_followups.py}). GitHub's push record (\path{results/survey/pushes.json}) shows pre-registrations 1--\pushPublic{} public within \pushMaxLag{} seconds of their commits; pre-registration~6 became public only with this paper's push (its jobs carry its hash).

\end{document}